\documentclass[conference]{IEEEtran}
\usepackage{times}

\usepackage[numbers]{natbib}
\usepackage{multicol}

\usepackage{amsmath,amssymb,amsfonts}
\usepackage{graphicx}
\usepackage{booktabs}
\usepackage{multirow}
\usepackage{xcolor}
\usepackage{tikz}
\usepackage[skins]{tcolorbox}
\usetikzlibrary{shadows.blur}
\definecolor{figBlue}{HTML}{BDD7EE}
\definecolor{figBlueLt}{HTML}{DEEBF7}
\definecolor{figBlueInk}{HTML}{2E75B6}
\definecolor{figOrange}{HTML}{F8CBAD}
\definecolor{figOrangeLt}{HTML}{FCE5D5}
\definecolor{figOrangeInk}{HTML}{DB5003}
\definecolor{figGreen}{HTML}{C5E6CE}
\definecolor{figGreenInk}{HTML}{245840}
\definecolor{figCard}{HTML}{F2F2F2}
\definecolor{figGray}{HTML}{D9D9D9}
\definecolor{figGrayInk}{HTML}{767171}
\newcommand{\figHead}[1]{\fontencoding{T1}\fontfamily{Caladea-TLF}\fontseries{b}\fontshape{n}\fontsize{#1}{#1}\selectfont}
\newcommand{\figText}[1]{\fontencoding{T1}\fontfamily{Crlt-TLF}\fontseries{m}\fontshape{n}\fontsize{#1}{#1}\selectfont}
\newcommand{\figBold}[1]{\fontencoding{T1}\fontfamily{Crlt-TLF}\fontseries{b}\fontshape{n}\fontsize{#1}{#1}\selectfont}
\tikzset{
  fig soft/.style={blur shadow={shadow blur steps=5,shadow blur radius=1pt,
    shadow xshift=.7pt,shadow yshift=-.9pt,shadow opacity=32}},
  fig card/.style={fill=figCard,rounded corners=3pt,fig soft},
  fig box/.style={draw=black,line width=.5pt,rounded corners=1.6pt},
  fig arrow/.style={draw=black,line width=.6pt,-latex}}
\newtcolorbox{appcard}[3][]{enhanced,colback=white,colframe=black,coltitle=black,colbacktitle=#2,
  boxrule=.5pt,titlerule=.5pt,arc=2pt,left=6pt,right=6pt,top=4pt,bottom=4pt,toptitle=2pt,bottomtitle=2pt,
  fonttitle=\figHead{9.5},fontupper=\footnotesize,title={#3},before upper={\setlength{\parskip}{3pt}\setlength{\multicolsep}{0pt}},#1}
\newtcolorbox{newpart}{blanker,borderline west={1.4pt}{-4.2pt}{figOrangeInk},
  before skip=4pt,after skip=4pt,before upper={\setlength{\parskip}{3pt}}}
\newcommand{\cardphoto}[1]{\par\textcolor{figGrayInk}{[Photograph: #1]}\par}
\newcommand{\omitted}{\textcolor{figGrayInk}{[...]}}
\newcommand{\figToolIcon}{%
  \tikz[baseline=.6pt,x=1pt,y=1pt,line width=.75pt,line cap=round,line join=round]{
    \path (0,0) rectangle (10,7);
    \draw (2.6,1.4) -- (.5,3.5) -- (2.6,5.6) (7.4,1.4) -- (9.5,3.5) -- (7.4,5.6) (4.2,.7) -- (5.8,6.3);}}
\newcommand{\figSkillIcon}{%
  \tikz[baseline=.6pt,x=1pt,y=1pt,line width=.65pt,line cap=round,line join=round]{
    \path (0,0) rectangle (6.4,7);
    \draw[rounded corners=.5pt] (.3,0) -- (.3,7) -- (4,7) -- (6.1,4.9) -- (6.1,0) -- cycle;
    \draw[line width=.5pt] (1.7,3.7) -- (3.2,3.7) (1.7,1.8) -- (4.7,1.8);}}
\definecolor{mmOrange}{HTML}{FAA61A}
\definecolor{mmCyan}{HTML}{4FC6E0}
\definecolor{mmPink}{HTML}{EE2D67}
\definecolor{mmInk}{HTML}{414142}
\newcommand{\mmlabLogo}[1]{\resizebox{!}{#1}{%
\begin{tikzpicture}[x=.1pt,y=-.1pt]
  \useasboundingbox (0,0) rectangle (512,146.3);
  \fill[mmOrange] (0,33.15) -- (27.6,16.98) -- (55,33.15) -- (56,33.15) -- (56,65.49) -- (27.6,65.49) -- cycle;
  \fill[mmOrange] (109.2,65.49) -- (110.2,65.49) -- (137.6,49.32) -- (165.4,65.49) -- (137.6,97.83) -- (110.2,97.83) -- (109.2,96.83) -- cycle;
  \fill[mmOrange] (26.6,80.66) -- (27.6,80.66) -- (55,96.83) -- (55,97.83) -- (27.6,114) -- (26.6,113) -- cycle;
  \fill[mmCyan] (55,16.1) -- (82.6,0) -- (110.2,16.1) -- (110.2,33.15) -- (82.6,65.49) -- (55,66.49) -- cycle;
  \fill[mmCyan] (55,96.83) -- (82.6,80.66) -- (110.2,96.83) -- (110.2,97.83) -- (165.4,65.49) -- (165.4,130.17) -- (137.6,146.34) -- (136.6,145.34) -- (136.6,116) -- (110.2,130.17) -- (83.6,116) -- (83.6,145.34) -- (82.6,146.34) -- (55,130.17) -- cycle;
  \fill[mmPink] (0,33.15) -- (55,65.49) -- (110.2,33.15) -- (110.2,97.83) -- (82.6,81.66) -- (55,97.83) -- (27.6,81.66) -- (27.6,114) -- (0,97.83) -- cycle;
  \fill[mmPink] (82.6,114) -- (110.2,130.17) -- (82.6,146.34) -- cycle;
  \fill[mmOrange] (137.6,114) -- (110.2,130.17) -- (137.6,146.34) -- cycle;
  \fill[mmInk,even odd rule] (202.72,26.88) -- (213.97,26.88) -- (213.97,43.8) -- (247.85,43.8) -- (247.85,26.88) -- (259.25,26.88) -- (259.25,69.75) -- (247.85,69.75) -- (247.85,53.02) -- (213.97,53.02) -- (213.97,69.75) -- (202.72,69.75) -- cycle;%
  \fill[mmInk,even odd rule] (265.48,27) -- (276.77,27) -- (276.77,48.83) -- (306.5,27) -- (323.93,27) -- (297.88,46) -- (323.68,69.75) -- (308,69.75) -- (289.68,52.25) -- (276.77,61.67) -- (276.77,69.75) -- (265.48,69.75) -- cycle;%
  \fill[mmInk,even odd rule] (329,26.88) -- (329,47.81) .. controls (329,65.12) and (339.06,70.33) .. (355.77,70.33) .. controls (373,70.33) and (382.64,65.12) .. (382.64,47.81) -- (382.64,26.88) -- (371.5,26.88) -- (371.5,49.88) .. controls (371.5,56.75) and (366.12,60.94) .. (355.77,60.94) .. controls (345.25,60.94) and (340.59,56.75) .. (340.59,49.88) -- (340.59,26.88) -- cycle;%
  \fill[mmInk,even odd rule] (202.72,78.12) -- (217.68,78.12) -- (235.12,107.75) -- (252.78,78.12) -- (267.73,78.12) -- (267.73,120.62) -- (256.48,120.62) -- (256.48,92.4) -- (239.22,120.62) -- (230.97,120.62) -- (214,92.4) -- (214,120.62) -- (202.72,120.62) -- cycle;%
  \fill[mmInk,even odd rule] (274.1,78.12) -- (289.18,78.12) -- (306.75,107.75) -- (324.15,78.12) -- (339.23,78.12) -- (339.23,120.62) -- (328.1,120.62) -- (328.1,92.03) -- (310.85,120.62) -- (302.35,120.62) -- (285.38,92.03) -- (285.38,120.62) -- (274.1,120.62) -- cycle;%
  \fill[mmInk,even odd rule] (345.7,78.12) -- (356.75,78.12) -- (356.75,111.17) -- (389.32,111.17) -- (389.32,120.62) -- (345.7,120.62) -- cycle;%
  \fill[mmInk,even odd rule] (394.65,120.62) -- (416.38,78.12) -- (431.35,78.12) -- (453.38,120.62) -- (440.75,120.62) -- (436.48,111.62) -- (411.5,111.62) -- (406.9,120.62) -- cycle
    (424.05,87) -- (432.15,103.38) -- (415.57,103.38) -- cycle;%
  \fill[mmInk,even odd rule] (459.12,78.12) -- (498.69,78.12) .. controls (504.88,78.12) and (509.3,82.75) .. (509.3,88.81) .. controls (509.3,91.94) and (507.75,96.19) .. (506,97.56) .. controls (510.06,100) and (512,104.25) .. (512,108) .. controls (512,115.88) and (506.62,120.62) .. (500.5,120.62) -- (459.12,120.62) -- cycle
    (470.55,86.35) -- (492.25,86.35) .. controls (497.75,86.35) and (497.95,88.25) .. (497.95,90.35) .. controls (497.95,92.44) and (497.75,94.8) .. (492.25,94.8) -- (470.55,94.8) -- cycle
    (470.55,103.47) -- (497,103.47) .. controls (499.5,103.47) and (500.5,104.5) .. (500.5,108.83) .. controls (500.5,109.31) and (499.5,111.99) .. (497,111.99) -- (470.55,111.99) -- cycle;%
\end{tikzpicture}}}
\usepackage[caption=false,font=footnotesize]{subfig}
\usepackage{algorithm}
\usepackage{algpseudocode}
\algrenewcommand\alglinenumber[1]{\footnotesize #1}%
\let\labelindent\relax
\usepackage{enumitem}
\usepackage{microtype}

\usepackage[bookmarks=true]{hyperref}
\hypersetup{
    pdftitle={Scaling Unattended Evolution of Robot-Use Agents in the Real World},
    pdfauthor={Ting Mao, Hao Shi, Bin Qiu, Kai Cheng, Yiming Meng, Yanming Shao, Yao Mu, Ping Luo},
    pdfsubject={arXiv Technical Report}
}
\usepackage[capitalise,noabbrev]{cleveref}
\DeclareUrlCommand\code{}%

\newcommand{\framework}{COHERE}
\DeclareRobustCommand{\rev}[1]{#1}
\let\currentrev\rev
\let\transitionrev\rev

\makeatletter
\def\@IEEEauthorblockAtopspace{1.0ex}%
\let\cohere@oldmaketitle\@maketitle
\renewcommand{\@maketitle}{\cohere@oldmaketitle
  \begin{minipage}{\textwidth}
    \centering
    \includegraphics[width=\textwidth,interpolate=true]{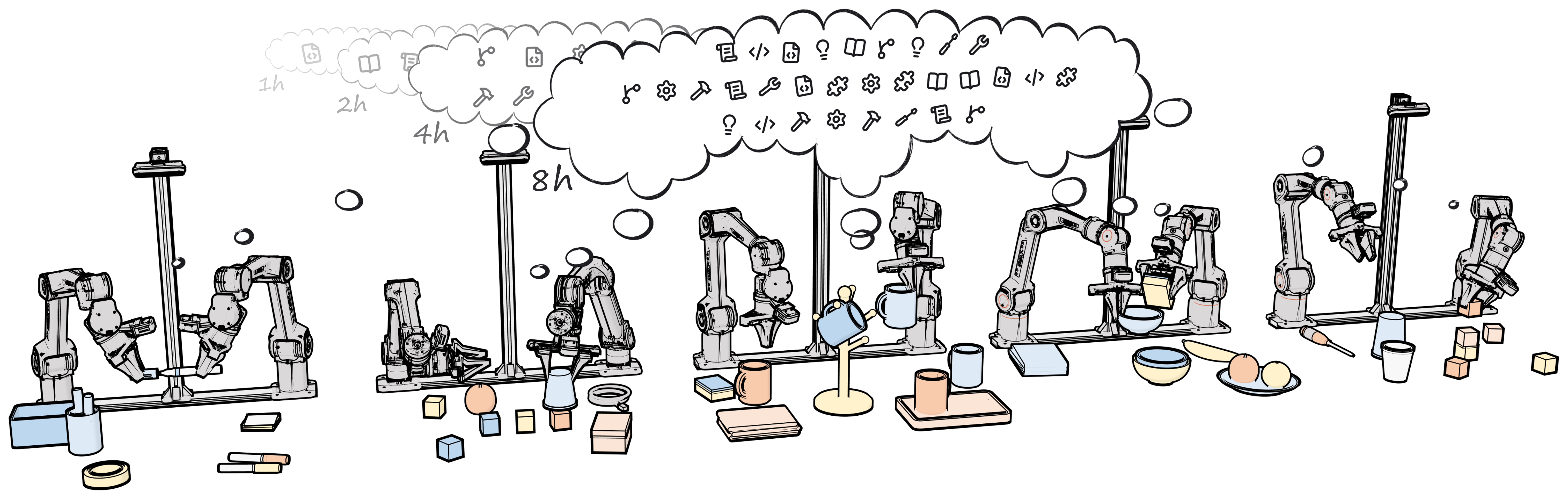}\par
    \vspace{-6pt}%
    \def\@captype{figure}
    \setcounter{figure}{0}%
    \caption{\textbf{\framework{} in the real world.} Bimanual robots with different embodiments evolve in parallel with no human resets. Their experience merges into one shared library of skills and tools, which keeps growing over hours of unattended operation.}
    \label{fig:teaser}
  \end{minipage}
  \vspace{1.2em}}
\makeatother

\begin{document}

\title{Scaling Unattended Evolution of Robot-Use Agents in the Real World}

\author{%
\IEEEauthorblockN{Ting Mao\textsuperscript{1,5}, Hao Shi\textsuperscript{2}, Bin Qiu\textsuperscript{3}, Kai Cheng\textsuperscript{1}, Yiming Meng\textsuperscript{4}, Yanming Shao\textsuperscript{2,*}, Yao Mu\textsuperscript{4}, Ping Luo\textsuperscript{2,\textdagger}}
\IEEEauthorblockA{{\small \textsuperscript{1}Zhejiang University \quad \textsuperscript{2}The University of Hong Kong \quad \textsuperscript{3}Southeast University \quad \textsuperscript{4}Shanghai Jiao Tong University \quad \textsuperscript{5}Kinetix AI}\\[0.25em]
{\footnotesize \textsuperscript{*}~Project Lead \qquad \textsuperscript{\textdagger}~Corresponding author}}%
}

\AddToHookNext{shipout/foreground}{%
  \put(\dimexpr1in+\hoffset+\oddsidemargin+\textwidth\relax,-10.5mm){%
    \llap{\raisebox{-.5\height}{\includegraphics[width=36mm]{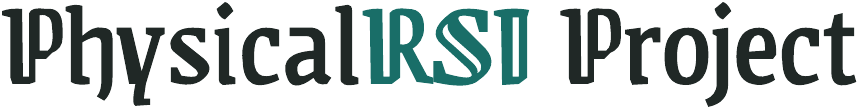}}%
      \hspace{4mm}\raisebox{-.5\height}{\mmlabLogo{6mm}}}}}
\maketitle
\thispagestyle{plain}
\pagestyle{plain}

\begin{abstract}
Robot-use agents (RUAs) offer a promising path toward continual self-improvement through real-world interaction without updating model weights.
However, sustaining such interaction often requires human intervention to reset the environment between trials.
A natural solution is to let RUAs reset the environment themselves.
While execution and reset often pursue opposing goals, they rely on many of the same manipulation tools and skills.
We introduce Co-evolving Hierarchical Execute-Reset Agents (\framework{}), a framework for unattended self-improvement that separates role-specific contexts while sharing tools and skills learned from experience.
An executor and a resetter use separate high-level planners (System~2) but share a low-level execution agent (System~1).
To learn from complete episode traces without interrupting physical interaction, an asynchronous writer-reviewer process distills experience from both roles into a shared library of tools and skills.
We deployed \framework{} on five bimanual robots spanning three embodiments for over 200 robot-hours without human intervention.
Across ten manipulation tasks, fresh agents equipped with the evolved library but no prior episode memory achieved an 82\% success rate, outperforming ASPIRE by 58\%.
Agents adapted existing tools and skills to solve unseen tasks such as bow tying and bridge assembly. Moreover, 87\% of evolved tools and skills were reused across embodiments.
Demonstrations are available at \url{https://hydrofoooil.github.io/COHERE}.

\end{abstract}

\IEEEpeerreviewmaketitle

\section{Introduction}
\label{sec:intro}

Enabling robots to adapt to diverse manipulation tasks remains a central challenge in robotics.
While vision-language-action models (VLAs)~\cite{kim2025openvla,pi2025pi05,shi2026memoryvla++,shi2026memoryvla,zitkovich2023rt2} and world action models (WAMs)~\cite{li2026lingbotva,ye2026dreamzero} have made substantial progress toward this goal, they typically require further training to incorporate new experience~\cite{pi2025pistar06}.
Inspired by computer-use agents (CUAs)~\cite{cheng2024seeclick,openai2025cua}, robot-use agents (RUAs)~\cite{fastrua2026,isola2026rua} leverage frontier foundation models~\cite{anthropic2026robotics,openai2023gpt4} to control robots by writing code, calling tools and consulting skills.
Through interaction, RUAs can refine existing tools, develop new ones, and distill reusable skills from experience, continually expanding their capabilities without updating model weights.
This opens up a promising path toward scaling robotic capabilities through continual self-improvement based on real-world interaction.

However, sustaining such self-improvement in the real world remains challenging. Robots often change their environment while executing tasks, requiring human intervention to reset it between trials. 
A natural solution is to let RUAs reset the environment themselves.
Yet, task execution and environment reset often pursue opposite goals. Sharing a single planning context can therefore lead to interference between the two. 
Despite their different goals, execution and reset often rely on the same manipulation tools and skills. Keeping the two agents entirely separate would limit their ability to learn from each other.
Ideally, these shared tools and skills should evolve through experience from both execution and reset. In practice, relying on the acting agents to reflect on their own experience limits learning to their partial, pruned contexts and interrupts physical interaction.
Our key insight is to \textit{decouple processes that require distinct contexts while sharing capabilities that benefit from collective experience.}

Building on this insight, we introduce Co-evolving Hierarchical Execute-Reset Agents (\framework{}), a framework for unattended self-improvement in real-world bimanual manipulation.
\framework{} pairs an executor that performs manipulation tasks with a resetter that evaluates the outcome and prepares the workspace for the next trial without human intervention.
Each role has its own high-level planner (System 2) that decomposes its task into subgoals. Both planners delegate these subgoals to a single low-level agent (System 1) that calls tools and consults skills from a shared library.
This turns environment resets into an additional source of experience, allowing both execution and reset to contribute to the evolution of a shared library of tools and skills.
To improve the shared library without interrupting physical interaction, we distill experience from both roles in the background. 
A writer analyzes complete episode traces to identify recurring bottlenecks and develop or refine reusable tools and skills. A reviewer checks each proposed update for usefulness and safety before it enters the library.
Through a common control interface, robots with different embodiments can also contribute to and draw on the same library.

We deployed \framework{} on five bimanual robots spanning three embodiments, completing 311 episodes over 200.6 robot-hours without human intervention. 
Across ten manipulation tasks, fresh agents equipped with the evolved library but no prior episode memory achieved an 82\% success rate, outperforming ASPIRE~\cite{lu2026aspire} by 58\%.
Removing the shared library or the high-level planner reduced the success rate to 46\% and 56\%, respectively.
The advantage was most pronounced on long-horizon tasks, where success depended on both the shared library and the high-level planner.
The gains extended to unseen tasks such as bow tying and bridge assembly, which agents solved by adapting skills learned elsewhere.
Examining how the library evolved, we found that most skills emerged in the first third of the library updates, while subsequent updates primarily refined existing skills. 
The evolved tools and skills were widely reused across roles and embodiments. The same tools served both execution and reset, and 87\% of the evolved tools and skills were consulted or called by robots with different embodiments from their contributors. 

Our main contributions are as follows:
\begin{enumerate}[label=\arabic*), wide=\parindent, leftmargin=0pt]
    \item We introduce \framework{}, a framework that enables unattended self-improvement of RUAs in the real world by separating role-specific contexts while sharing skills and tools learned from experience.
    \item We develop a hierarchical execute-reset architecture with separate high-level planners (System 2) and a shared low-level execution agent (System 1), alongside an asynchronous writer-reviewer process that evolves shared skills and tools from complete episode traces from both roles.
    \item Across 200.6 robot-hours of autonomous interaction with five bimanual robots, \framework{} achieves an 82\% success rate on ten manipulation tasks, outperforming ASPIRE by 58\% and demonstrating skill transfer across tasks and embodiments.
\end{enumerate}

\section{Related Work}
\label{sec:related}

\textbf{Agentic robotics.} Foundation models have shifted robot control from fixed, task-specific policies toward modular, programmatic execution.
Early work used language models to select among pretrained skills (SayCan~\cite{ahn2022saycan}), replan from environment feedback (Inner Monologue~\cite{huang2023innermonologue}), and write task plans as programs (ProgPrompt~\cite{singh2023progprompt}).
Code as Policies~\cite{liang2023code} showed that language models can generate executable code for robot control from modular APIs, and VoxPoser~\cite{huang2023voxposer} uses generated code to compose 3D value maps for motion planning.
Extending this idea to modern coding agents, CaP-X~\cite{fu2026capx} investigates systematic code generation and evaluation for robotic manipulation, 
while Robot-Use Agents~\cite{isola2026rua} model robot control after computer-use agents, where agents write, invoke, and debug programmatic tools. 
OpenRUA~\cite{chu2026openrua} shows that an off-the-shelf coding agent can control a robot with only terminal access to its native software interface.
\framework{} follows the design of the FastRUA runtime~\cite{fastrua2026}, 
which cuts wall-clock latency by compressing visual context, reducing perception--action round trips, and overlapping model inference with robot motion.
Our two-level architecture also draws on the dual-system paradigm adopted by generalist robot models such as GR00T N1~\cite{nvidia2025groot}, but whereas they implement System~1 as an end-to-end visuomotor policy, our System~1 is a coding agent operating with skills and tools continually distilled by an asynchronous evolution loop.

\textbf{Agent self-improvement.} Enabling agents to improve without weight updates has been widely explored in digital and simulated domains, for example through iterative self-feedback (Self-Refine~\cite{madaan2023selfrefine}), verbal reflection over trials (Reflexion~\cite{shinn2023reflexion}), insights extracted from past experience (ExpeL~\cite{zhao2024expel}), and open-ended executable skill libraries (Voyager~\cite{wang2023voyager}). 
Eureka~\cite{ma2024eureka} instead evolves reward code that is then used to train policies with reinforcement learning.
Closer to physical manipulation, ASPIRE~\cite{lu2026aspire} iteratively debugs and distills executable robot skills into a persistent library, with strong transfer across simulated benchmarks and real robots, but its large-scale discovery relies on simulation, and its real-world runs need human operators for resets and monitoring. 
EmbodiedEvo~\cite{li2026embodiedevo} distills feedback from simulated interaction into skills and lessons that fresh agents reuse in unseen scenes.
On real robots, PyRUA-REAL~\cite{wang2026pyruareal} retains experience as memory and executable skills, and RAX~\cite{huang2026rax} compiles online exploration into reusable programs but keeps a separate skill repository for each robot and relies on a human operator to reset the scene between trials.
In PhysicalRSI~\cite{physicalrsi2026}, System~2 revises System~1's control code based on trajectories from successful and failed trials.
\framework{} uses traces from both task execution and autonomous resets to refine a single library of skills and tools shared by robots of different embodiments. The Reviewer checks each update while the fleet continues to practice.

\begin{figure*}[t]
    \centering
    \includegraphics[width=\textwidth,interpolate=true]{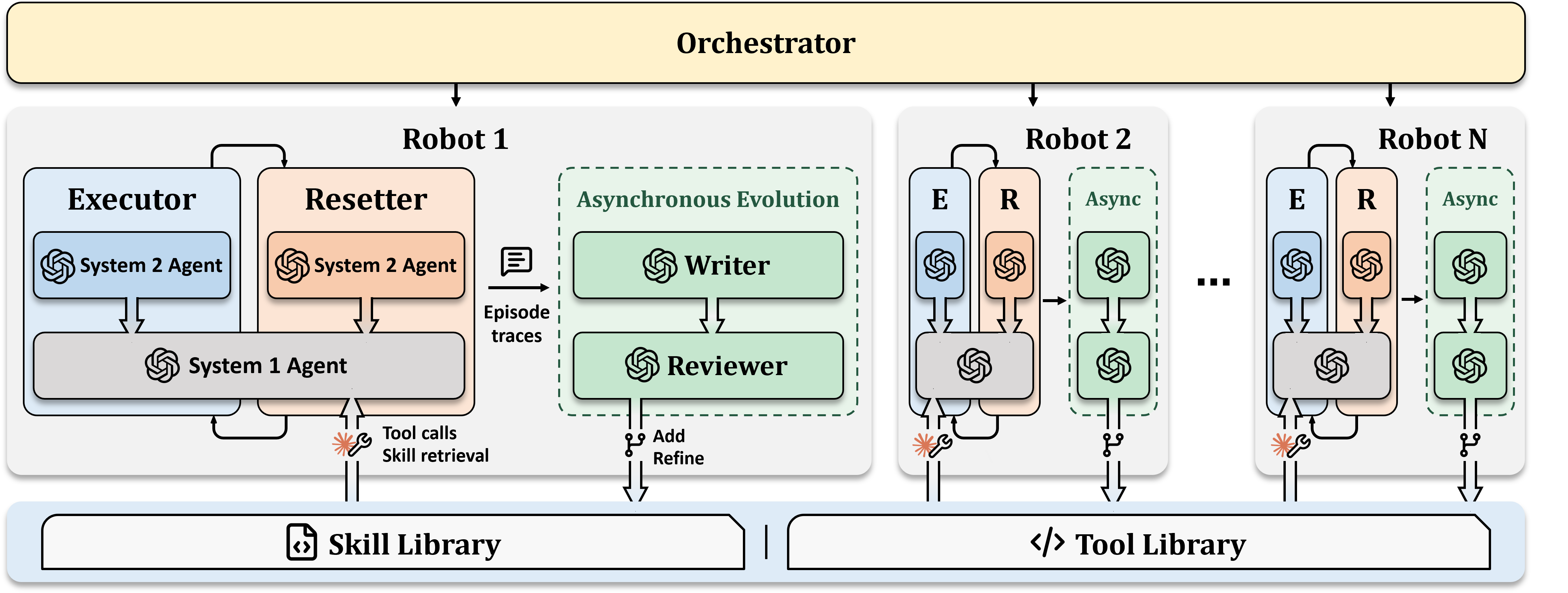}
    \caption{\textbf{Overview of \framework{}.} On each robot, the System~2 planners of the Executor and the Resetter alternate control over a shared System~1 agent that operates the robot.
    System~1 calls tools and retrieves skills from the shared libraries, assisted by a lightweight skill recommender.
    In parallel, an asynchronous evolution loop feeds compressed reasoning and action traces to a Writer that proposes skill and tool edits. 
    A Reviewer then checks each update before it is merged back.
    A central orchestrator coordinates $N$ robots of different embodiments evolving in parallel.}
    \label{fig:pipeline}
\end{figure*}

\textbf{Autonomous robot learning.} Large-scale self-supervised grasping showed that robots can gather their own training data over hundreds of hours~\cite{pinto2016supersizing} and across multiple arms~\cite{levine2018handeye}.
Sustaining real-world learning without human intervention has long been studied under reset-free reinforcement learning, 
which pairs forward task policies with dedicated reset policies (Leave No Trace~\cite{eysenbach2018leave}) and recasts resets as multi-task practice (Reset-Free Multi-Task RL; \citet{gupta2021reset}). 
While foundational, these methods rely on reward engineering and sample-intensive policy optimization that scale poorly to complex bimanual manipulation.
At the fleet level, AutoRT~\cite{ahn2024autort} orchestrates multiple real-world robots to gather diverse data, but uses it mainly for offline policy retraining. 
Open X-Embodiment~\cite{oneill2024openx} pools data from 22 robots to train policies that transfer across platforms, whereas \framework{} shares experience across embodiments as skills and tools, without policy training.
RoboClaw~\cite{li2026roboclaw} pairs manipulation policies with inverse recovery policies so that a robot can reset itself during data collection, but each manipulation policy needs its own learned reset policy.
Most closely related to our setting, ENPIRE~\cite{xiao2026enpire} deploys coding agents across a real-world bimanual fleet for autonomous policy improvement, but relies on fixed, task-specific reset interfaces built offline with human guidance, and searches for policies one task at a time. 
\framework{} instead needs no offline reset scripting. Its Resetter performs resets online through the same System~1 that executes tasks, so every reset also yields experience shared across embodiments.

\section{Method}
\label{sec:method}

\subsection{Problem Setting}
\label{sec:problem}

We consider a fleet of bimanual robots with different embodiments that operate unattended in the real world for long periods. 
At the start of each deployment, we assign each robot a list of practice tasks and provide the objects needed for those tasks.
Each task is specified by a natural-language instruction.
Which task to attempt next and how to arrange its initial scene are decided online by the agents (\cref{sec:roles}).
All agents are driven by frozen foundation models; only the shared skills and tools evolve (\cref{sec:library}).
Crucially, we decouple physical execution from library evolution. The agents operating the robot do not modify the shared libraries, while an asynchronous background loop distills new skills and tools from completed episode traces without stalling the hardware.

Whether an attempt succeeds or fails, the displaced objects usually leave a scene that no longer satisfies the initial conditions of other tasks. 
In each episode, the system starts from the scene left by the previous episode, first arranges a valid initial scene for the next task, and then executes that task. The key observation is that resetting is itself a manipulation task. It draws on the same capabilities as completing tasks, such as grasping, aligning, and placing, and yields valuable manipulation experience as well.

We evaluate whether the fleet can operate without manual scene resets, whether tools are reused across arm designs, and how often fresh agents succeed on the evaluation tasks with the evolved library.

\subsection{Hierarchical Agent Architecture}
\label{sec:roles}

\textbf{Role-specific System~2 with a shared System~1.} The Executor and the Resetter are each driven by a dedicated System~2 planner agent (\cref{fig:pipeline}). 
The Resetter's planner selects the next task, directs System~1 to set up a clean, uncluttered initial scene, and judges whether the Executor's attempt succeeded. 
The Executor's planner \rev{uses the current scene and System~1's progress reports to choose the next subgoal.}
Only the Resetter has access to the acceptance criteria, reducing the risk of self-evaluation bias.

\rev{On each robot, a single System~1 agent receives subgoals without knowing which planner sent them.}
It keeps a single session for the entire run and operates the robot by calling library tools or writing code directly.
\rev{A grasp or recovery strategy that System~1 discovers while setting up a task can therefore guide execution, and vice versa.}

\textbf{Communication and isolation between System~2 and System~1.} \rev{The planners share a planning skill and have access to RGB-D images and robot state. Only System~1 has permission to move the arms.}

\rev{System~2 can group related outcomes into one subgoal when no intermediate check or decision is needed. It sets and revises targets and stopping conditions as the scene changes, while System~1 chooses how to act.}
\transitionrev{In a placement task, the layout may be known in advance even when each grasp depends on the current scene.}
\currentrev{For example, the planner sent target coordinates for several pushpins in a single subgoal (\cref{fig:task_gallery}(f)).}

\rev{Because a subgoal can span several actions, System~1 distinguishes partial progress from success and failure. Its structured report describes what it has verified and where to resume, and can suggest how to overcome an obstacle. System~2 checks the report against its own observations and plans the remaining work without seeing the low-level action trace.}

\textbf{Orchestration.} An orchestrator coordinates the agents on every robot, handing control to the responsible agent in each phase. It also assembles system prompts for agents, manages their contexts, enforces permissions, syncs the shared libraries, and supervises daemons.
Appendix~\ref{app:prompts} gives excerpts of these prompts.

\subsection{Unattended Execute--Reset Loop and Asynchronous Evolution}
\label{sec:loop}

\Cref{alg:episode} shows the coupled online episode loop and asynchronous background evolution cycle on one robot. 
After synchronizing the shared libraries and applying any newly accepted library updates, each online episode runs three phases: setup, execution, and judgment.  
Humans can intervene in only three ways: starting or stopping a robot, taking over via the web console, and pressing the emergency stop.

\begin{figure}[t]
    \centering
    \includegraphics[width=\columnwidth,interpolate=true]{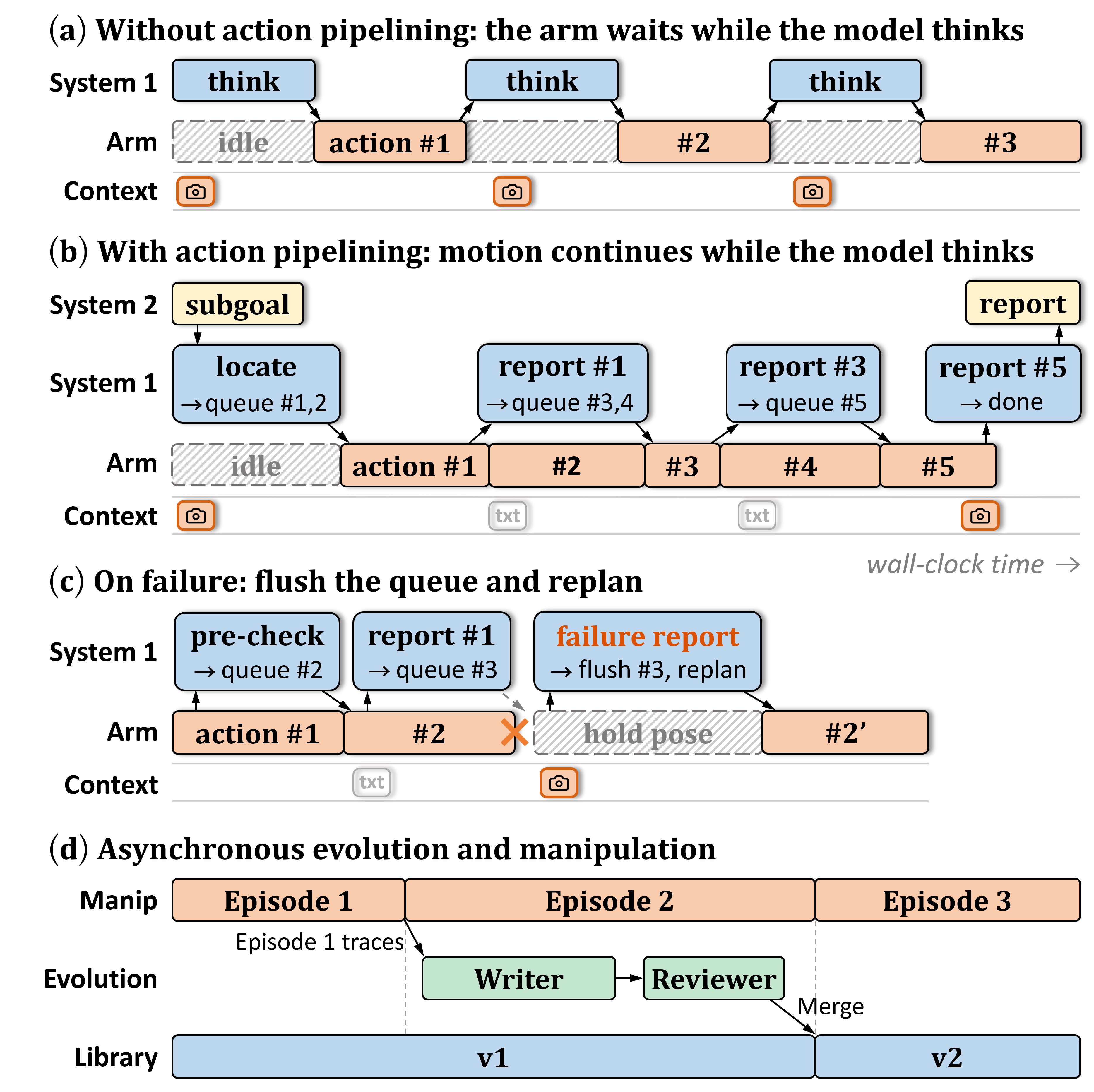}
    \caption{\textbf{Action pipelining and asynchronous evolution.} (a)~Without pipelining, the arm waits for each decision and every report includes images. (b)~System~1 plans while the arm moves. Only the report that empties the queue includes images. (c)~On failure, the queue is cleared and the arm holds its pose while System~1 replans from fresh images. (d)~The Writer and Reviewer refine skills and tools in the background, so the robot can continue its task without waiting for updates. Approved changes take effect between episodes.}
    \label{fig:runtime_timeline}
\end{figure}

Each robot runs its own asynchronous evolution cycle in the background. A Writer agent studies the reasoning and action traces of System~2 and System~1 from completed episodes, updating reusable skills and distilling recurring routines into self-checking composite tools.
System~2 has no access to low-level execution traces, while System~1 receives anonymized subgoals and operates with a pruned session history. Neither has access to the complete cross-level execution trace.
The Writer analyzes traces from both levels to identify recurring failure modes and redundant action sequences, and uses these observations to update skills and tools.
Once modified tools pass sandboxed unit tests, a Reviewer checks each proposed skill and tool for generality and safety. It returns rejected entries to the Writer with feedback and defers proposals that lack evidence of recurring need.
Skills and tools evolve in parallel with physical execution, so the robot can continue manipulating objects without waiting for the Writer or Reviewer (\cref{fig:runtime_timeline}(d)).

\algtext*{EndIf}%
\begin{algorithm}[t]
\caption{One episode and asynchronous evolution on one robot}
\label{alg:episode}
\small
\begin{algorithmic}[1]
\State \textbf{Sync \& Merge:} sync the library from \texttt{main}; apply any accepted modification and push to \texttt{main}
\State Summarize sessions every $K$ episodes
\State \textbf{Setup:} Resetter picks the next remaining task and has System~1 set up a clean initial scene
\If{setup succeeded}
    \State \textbf{Execute:} Executor attempts the task through System~1
    \State \textbf{Judge:} Resetter decides \texttt{success} or \texttt{failure}
\EndIf
\State \textbf{Close:} log episode
\Statex \hrulefill
\Statex \textit{Asynchronous Evolution Cycle (background, non-blocking):}
\State Compact S1/S2 reasoning and action traces and summarize statistics from new episode logs
\State \textbf{Write:} Writer studies the compacted traces and statistics, then edits tools (with tests) and skills in an isolated copy
\State \textbf{Verify:} run sandboxed unit tests on changed tools
\If{verification passes}
    \State \textbf{Review:} Reviewer evaluates each entry (\texttt{accept}, \texttt{reject}, or \texttt{defer})
    \State Stage accepted entries for the next episode; retain feedback and diffs
\EndIf
\end{algorithmic}
\end{algorithm}

\begin{figure*}[t]
    \centering
    \includegraphics[width=\textwidth]{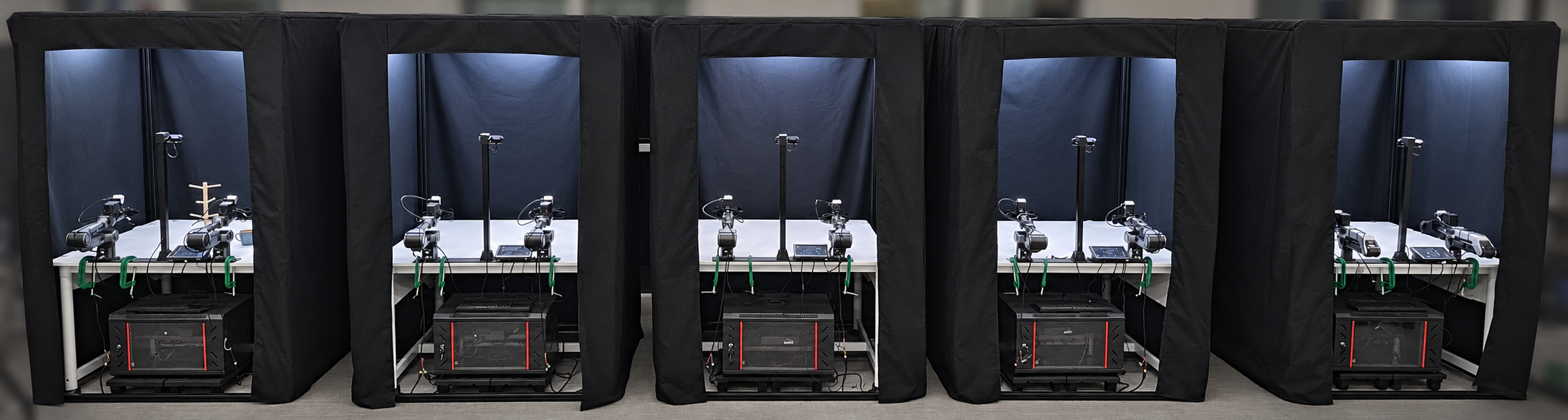}
    \caption{\textbf{Real-world fleet.} Two AgileX Piper~X stations, two AgileX Piper stations, and one ARX~X5 station share a single library of tools and skills.}
    \label{fig:real_robot}
\end{figure*}

\begin{figure}[t]
    \centering
    \includegraphics[width=\columnwidth,interpolate=true]{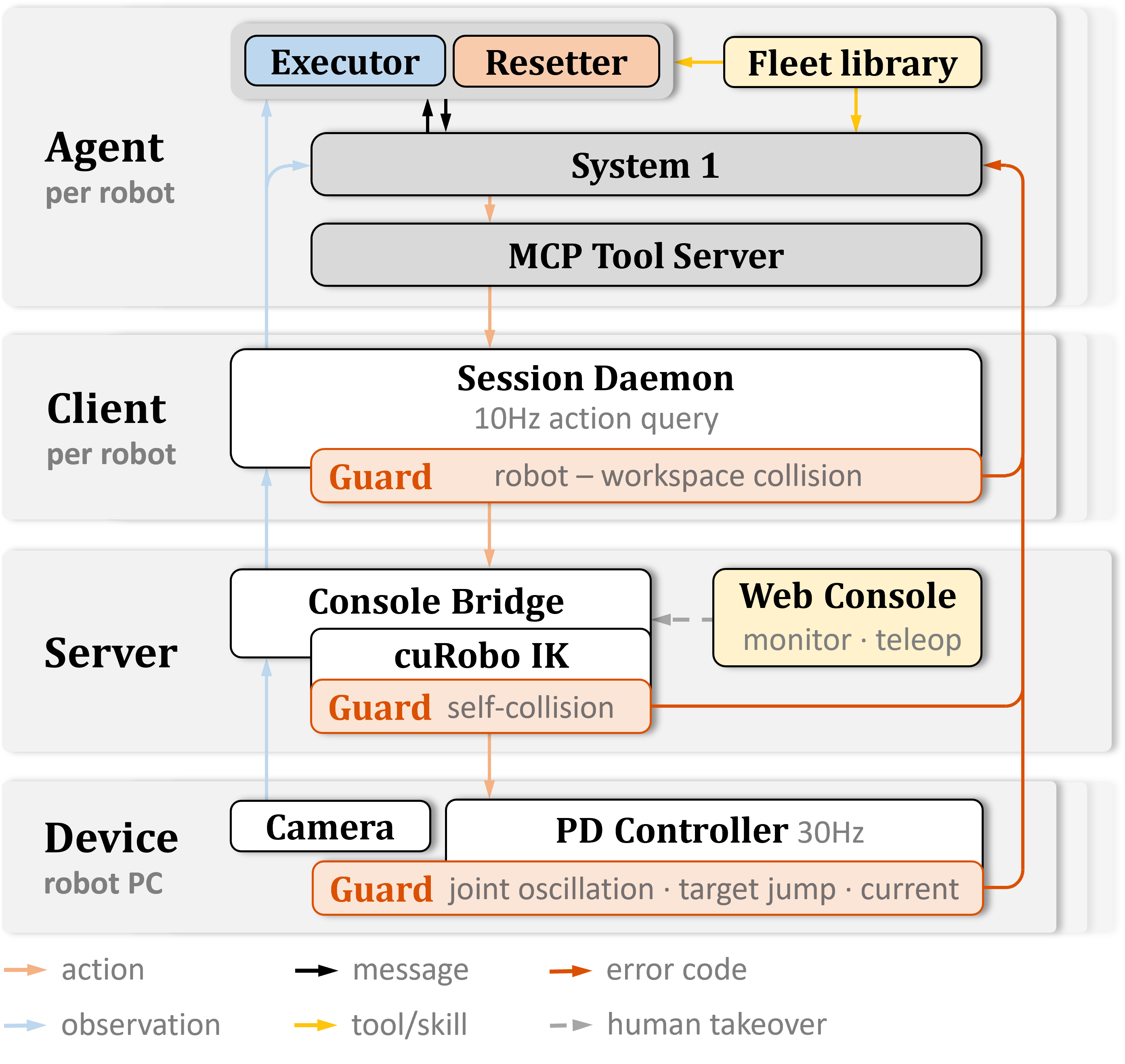}
    \caption{\textbf{Deployed software stack on one robot.} The stack spans four layers from the agents down to the robot PC, with actions flowing down and observations and error codes flowing up. Embodiment differences are confined to the collision models and IK below the tool server, and guards at three levels (red) reject unsafe targets.}
    \label{fig:runtime_arch}
\end{figure}

\subsection{Cross-Embodiment Skill and Tool Library}
\label{sec:library}

The fleet shares two kinds of experience: skills and tools. 
A skill is a rule written by an agent in natural language; it records only experience that transfers across tasks and embodiments and omits task-specific details. 
Skills are stored as Markdown files grouped by who uses them: manipulation skills for System~1 and planning skills shared by the two planners.
A tool is a Python module.
At the start of practice, the library provides four motion primitives for moving the end effector, opening and closing the gripper, probing for contact, and returning to a home pose. The Writer develops all other motion and perception tools during operation.

\textbf{Active skill recommendation and on-demand retrieval.} To keep the growing libraries from bloating the context and slowing down inference, System~1's system prompt contains only a brief catalog of core skills and tools that lists names and when to apply.
Agents can retrieve full library entries and documentation on demand through a keyword search tool.
Before each subgoal is passed to System~1, a lightweight Recommender selects relevant skills and tools from the library and provides them as hints.

\textbf{Evolution principles and review criteria.}
Library updates follow three principles: cross-task generalization, cross-embodiment reuse, and execution efficiency. Repeated open-loop sequences are consolidated into self-checking composite tools, while scene-dependent decisions remain with System~1.
The Writer modifies the library only when episode traces reveal a recurring need, preferring to refine or consolidate existing entries instead of accumulating duplicates. 
Before any update is merged, the Reviewer enforces these criteria by rejecting narrow, redundant, or unsafe edits and deferring additions whose utility is not yet established. The library is versioned with Git.
\subsection{Real-World Fleet Deployment and Low-Latency Runtime}
\label{sec:deployment}

Each robot is a bimanual station (\cref{fig:real_robot}) with overhead and wrist RGB-D cameras. A web console shows every agent's dialogue and actions in real time for passive monitoring, and a profiler records arm idle time, our measure of runtime efficiency.

In our software stack (\cref{fig:runtime_arch}), every tool call from System~1 goes through the MCP tool server, which exposes the same interface for all embodiments.
\currentrev{Tools specify end-effector poses so that the same tool can run unmodified across embodiments. The session daemon interpolates these poses at 10~Hz, the station server solves inverse kinematics with cuRobo~\cite{sundaralingam2023curobo}, and the robot PC tracks the resulting joint targets with a PD controller.}

\textbf{Safety guards.} To prevent damage, we place guards at three levels (\cref{fig:runtime_arch}). 
The session daemon rejects targets that violate workspace fences. 
The station server rejects targets that are unreachable or cause self-collision given the arms' URDF models and current joint states.
The robot PC detects sudden target jumps, joint oscillation, and abnormal contact inferred from joint currents.
Rejected actions flush the queue and return an error code for System~1 to replan. 
System~1 can also check the reachability of a batch of target poses before execution and inspect proposed grasps through 2D/3D grasp previews.

\begin{figure*}[!t]
\centering
\begingroup
\newcommand{\tgPhoto}[1]{\includegraphics[width=91pt,height=68.25pt]{#1}}
\newcommand{\tgHeader}[4]{%
  \path[fig box,fill=white] (4,#1) rectangle ++(91,-40);
  \path[fig box,fill=#2] (4,#1) rectangle ++(91,-11.5);
  \node[font=\figHead{7.5},anchor=base west] at (8,#1-8.4) {#3};
  \node[font=\figHead{7.5},anchor=base east] at (91,#1-8.4) {#4};}
\newcommand{\tgRow}[3]{%
  \node[font=\figText{8},anchor=base west] at (8,#1) {#2};
  \node[font=\figText{8},anchor=base east] at (91,#1) {#3};}
\newcommand{\tgTools}[6]{\tgHeader{86.5}{figBlue}{\figToolIcon\kern3pt Tool}{Calls}%
  \tgRow{67}{#1}{#2}\tgRow{58}{#3}{#4}\tgRow{49}{#5}{#6}}
\newcommand{\tgSkills}[6]{\tgHeader{43.5}{figOrange}{\figSkillIcon\kern3pt Skill}{Reads}%
  \tgRow{24}{#1}{#2}\tgRow{15}{#3}{#4}\tgRow{6}{#5}{#6}}
\newcommand{\tgPanel}[4]{%
  \begin{tikzpicture}[x=1pt,y=1pt,baseline=0pt,every node/.style={inner sep=0pt}]
    \path[fig card] (0,0) rectangle (99,174);
    \node[font=\figHead{8.5},anchor=base] at (49.5,163.5) {#1};
    \begin{scope}
      \clip[rounded corners=2pt] (4,90) rectangle ++(91,68.25);
      \node[anchor=south west] at (4,90) {#2};
    \end{scope}
    \draw[line width=.5pt,rounded corners=2pt] (4,90) rectangle ++(91,68.25);
    \tgTools#3
    \tgSkills#4
  \end{tikzpicture}}
\noindent
\tgPanel{(a) Cup hanging}%
  {\tgPhoto{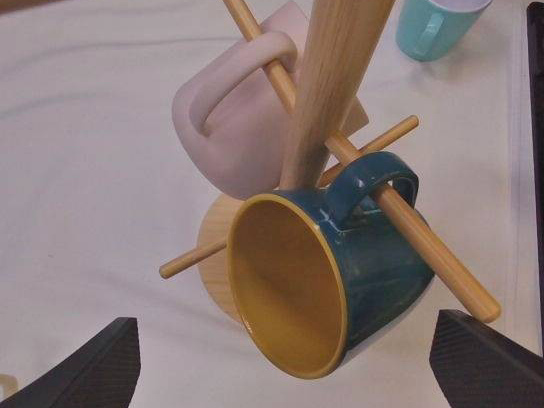}}%
  {{queue}{55}{measure\_3d}{25}{reachable}{22}}%
  {{tilted-grasp}{4}{wrist-view}{4}{tip-insertion}{3}}%
\hfill
\tgPanel{(b) Table sweeping}%
  {\tgPhoto{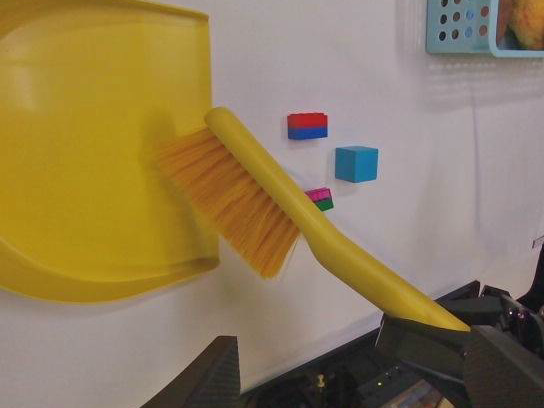}}%
  {{queue}{84}{reachable}{43}{measure\_3d}{23}}%
  {{tilted-grasp}{2}{handle-regrasp}{2}{sweep-lip}{2}}%
\hfill
\tgPanel{(c) Number puzzle}%
  {\tgPhoto{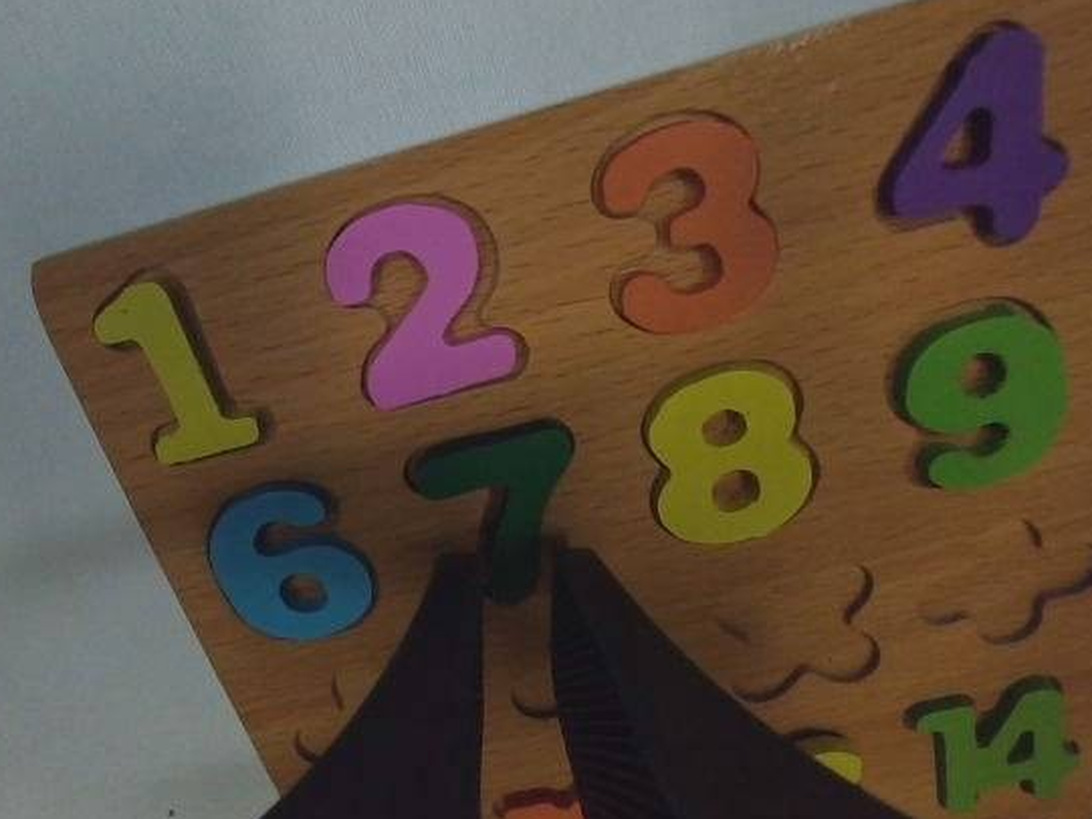}}%
  {{wrist\_project}{1,045}{tcp\_poses}{968}{scene\_gap}{125}}%
  {{tilted-grasp}{54}{flip-flat}{33}{recess-fit}{33}}%
\hfill
\tgPanel{(d) Pencil case}%
  {\tgPhoto{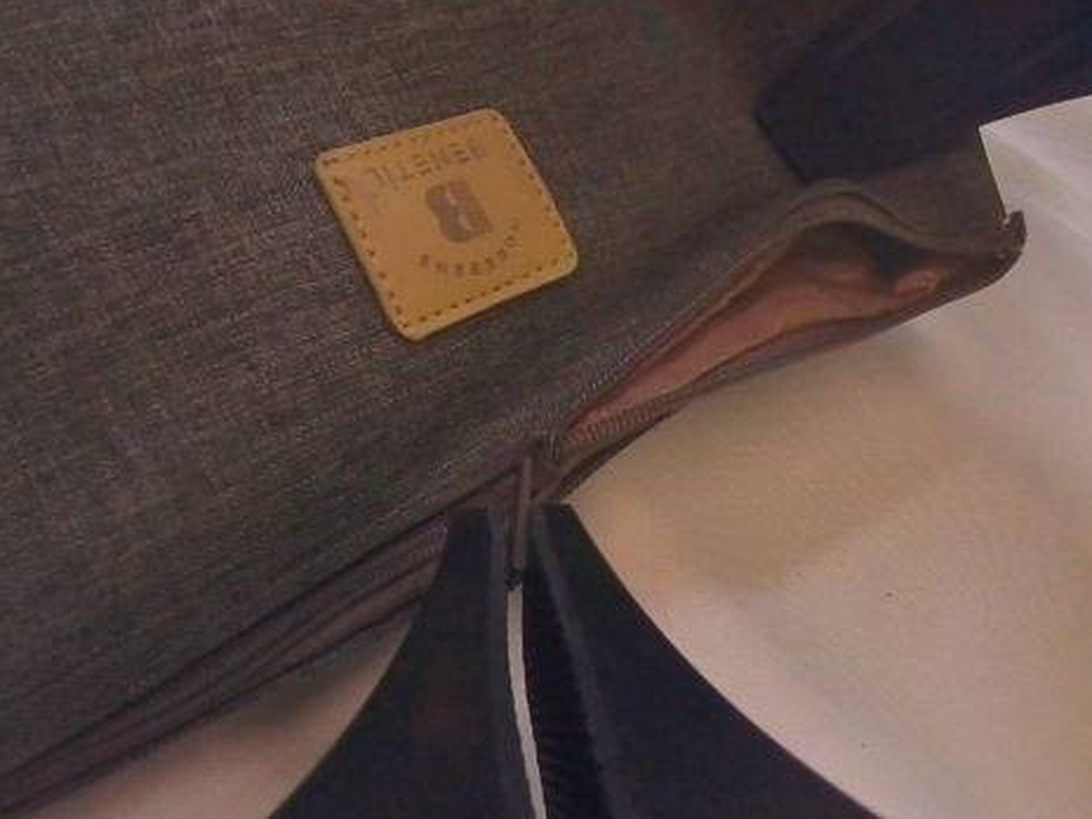}}%
  {{tcp\_poses}{78}{scene\_gap}{49}{wrist\_project}{24}}%
  {{close-work}{6}{tilted-grasp}{6}{zipper}{5}}%
\hfill
\tgPanel{(e) Rose placement}%
  {\tgPhoto{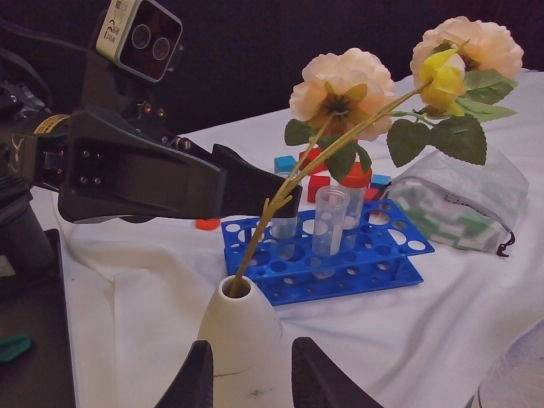}}%
  {{reachable}{33}{observe}{29}{queue}{29}}%
  {{tip-insertion}{3}{held-tip}{2}{wrist-view}{2}}%
\par\vspace{5pt}
\noindent
\tgPanel{(f) Pushpin lettering}%
  {\tgPhoto{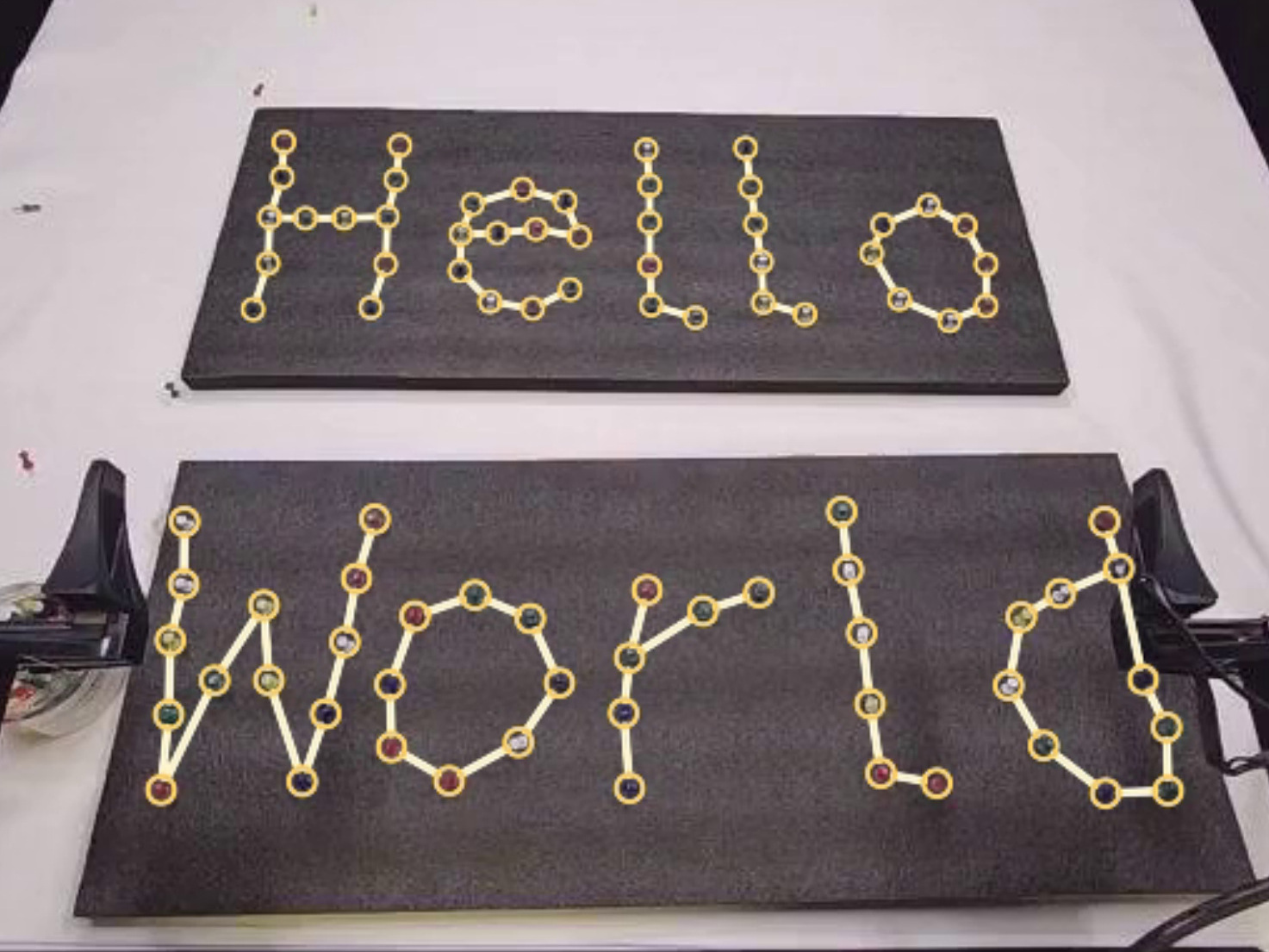}}%
  {{wrist\_project}{294}{tcp\_poses}{106}{arm\_gap}{4}}%
  {{close-work}{5}{tilted-grasp}{3}{thin-pinch}{2}}%
\hfill
\tgPanel{(g) Unlocking}%
  {\tgPhoto{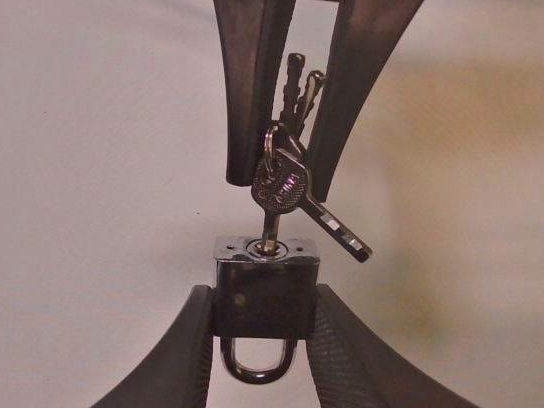}}%
  {{observe}{2,348}{move\_to\_pose}{638}{queue}{337}}%
  {{anchor-clearance}{39}{tip-insertion}{37}{close-work}{33}}%
\hfill
\tgPanel{(h) Bow tying}%
  {\tgPhoto{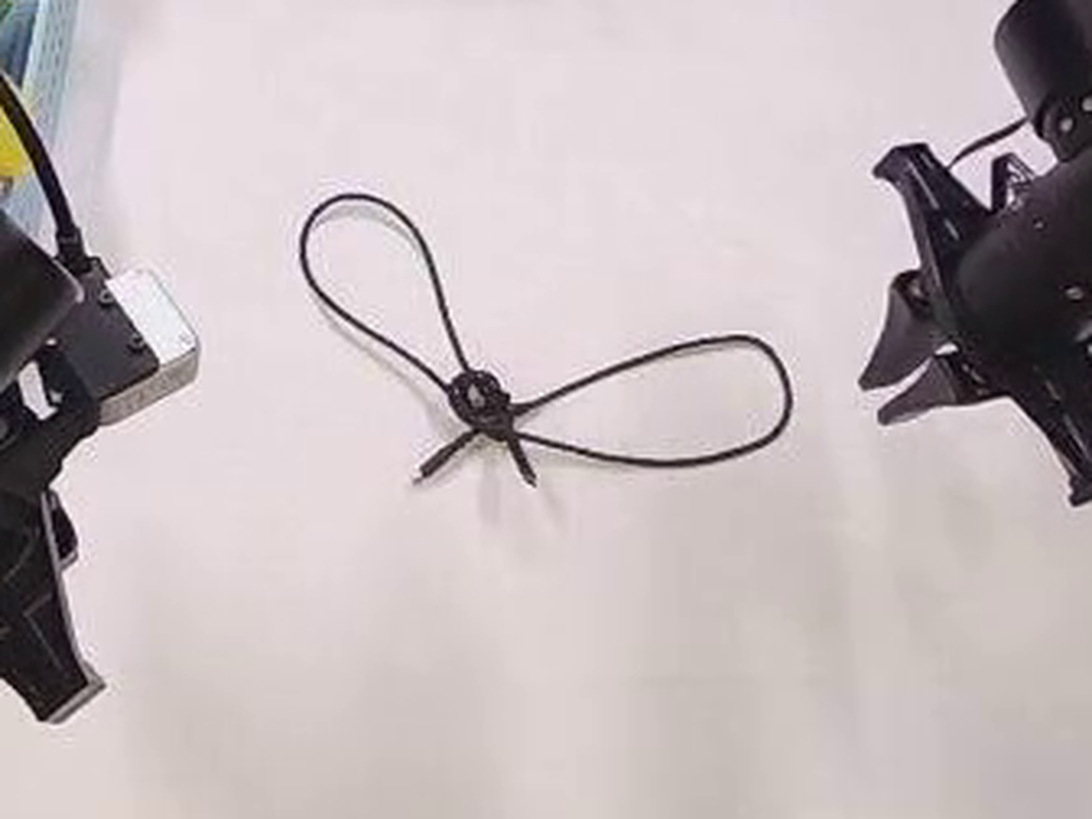}}%
  {{scene\_gap}{70}{wrist\_project}{52}{tcp\_poses}{44}}%
  {{close-work}{6}{cord-loop}{5}{thin-pinch}{5}}%
\hfill
\tgPanel{(i) Da Vinci bridge}%
  {\tgPhoto{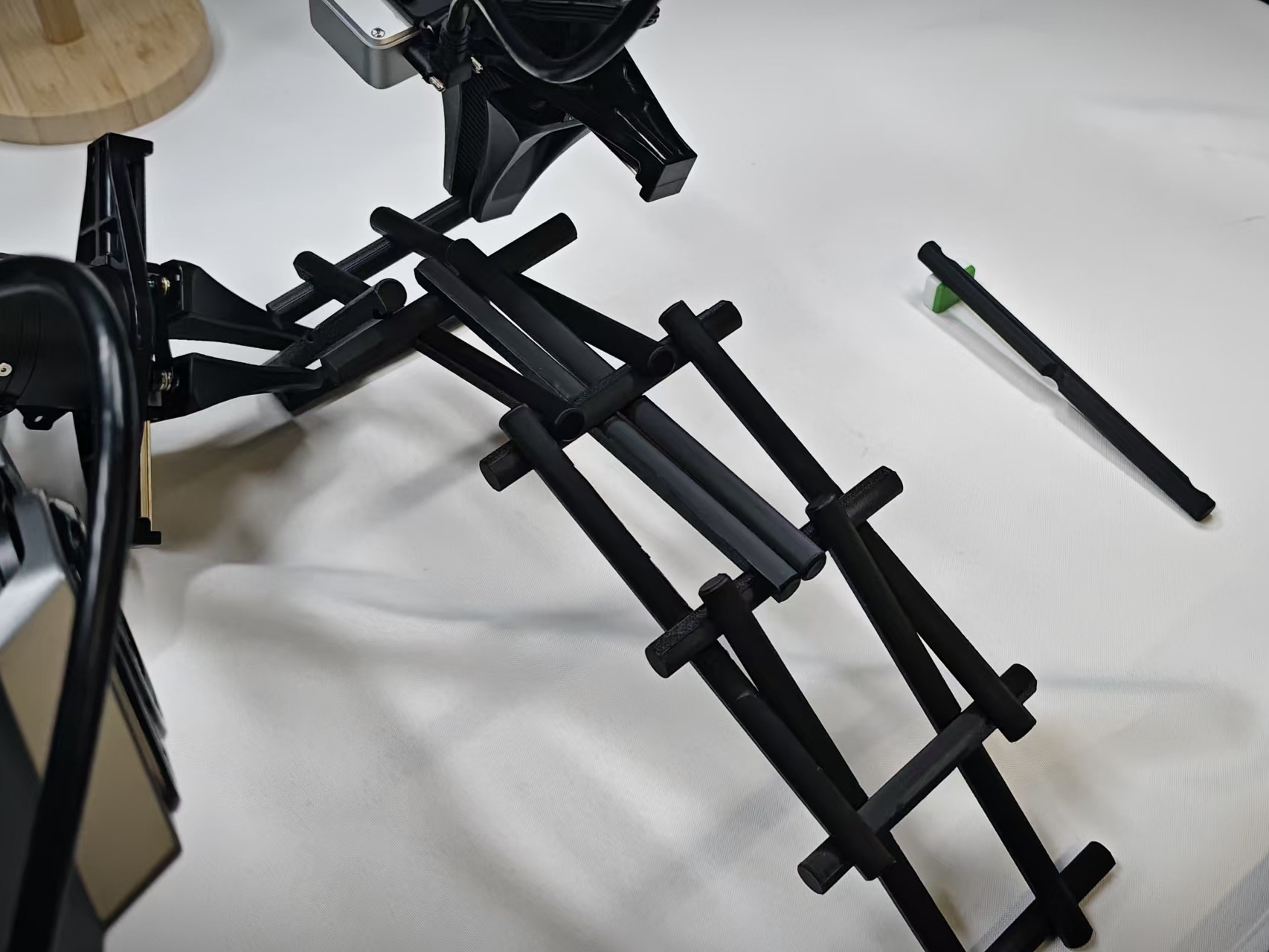}}%
  {{wrist\_project}{583}{tcp\_poses}{198}{scene\_gap}{87}}%
  {{close-work}{13}{thin-pinch}{10}{tilted-grasp}{9}}%
\hfill
\tgPanel{(j) Liquid dosing}%
  {\tgPhoto{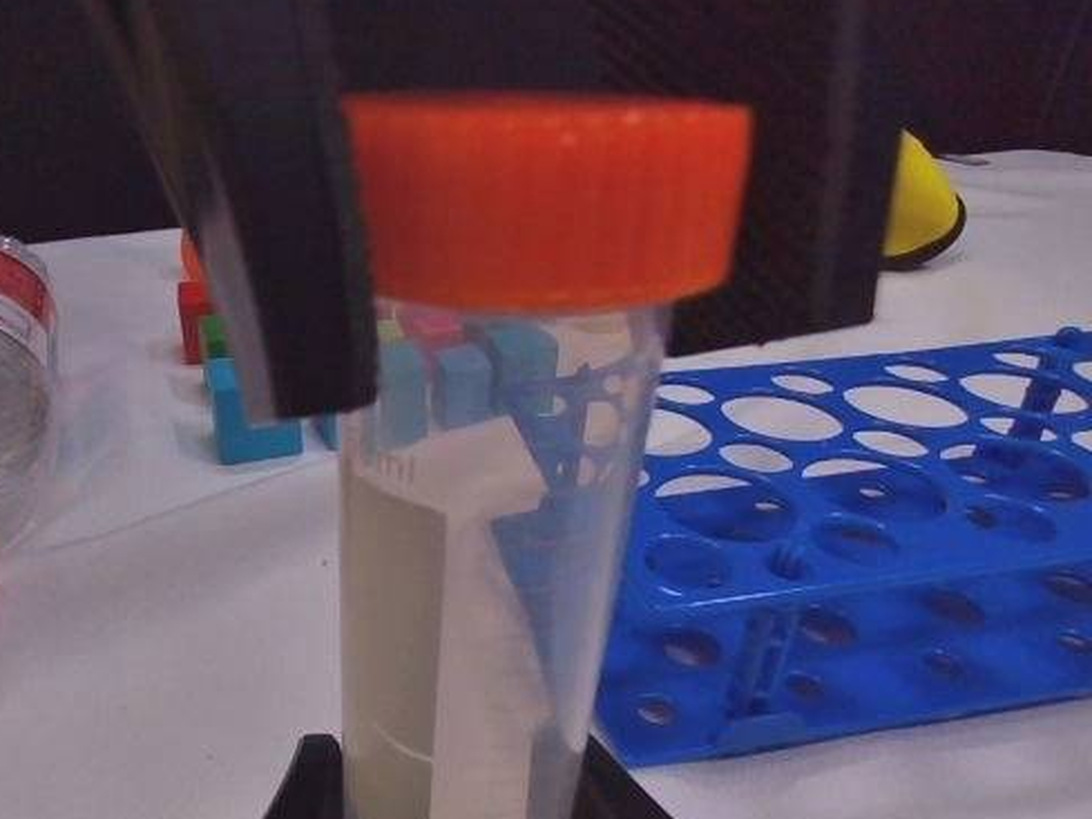}}%
  {{tcp\_poses}{85}{wrist\_project}{54}{scene\_gap}{50}}%
  {{close-work}{5}{tilted-grasp}{5}{wrist-view}{5}}%
\par
\endgroup
\caption{\textbf{Tool calls and skill reads across all ten evaluation tasks.}
Each panel shows the top three tools by calls and the top three skills by reads.}
\label{fig:task_gallery}
\end{figure*}

\textbf{Action pipelining and context management.} Following \mbox{FastRUA}~\cite{fastrua2026}, we overlap model inference with arm motion (\cref{fig:runtime_timeline}(a)--(c)). A motion tool queues its action and returns immediately, so System~1 keeps reasoning while the arm moves, and brief completion reports are pushed to it.
To limit context growth, only reports that empty the queue or signal a failure carry camera images. When System~1's session exceeds a length threshold, the orchestrator prunes older tool results, images, and reasoning traces, leaving placeholders pointing to the originals.
\section{Experiments}
\label{sec:experiments}

We first evaluate \framework{} with its evolved library on ten real-world manipulation tasks (\cref{sec:exp_eval}).
We then analyze the growth and refinement of the library during unattended operation (\cref{sec:exp_scaling}), the reuse of experience across roles and embodiments (\cref{sec:exp_fleet}), and the transfer of skills and tools to unseen tasks (\cref{sec:exp_ood}).
Finally, ablation studies isolate the contributions of the shared library, hierarchical planning, and asynchronous reflection (\cref{sec:exp_ablation}).

\subsection{Experimental Setup}
\label{sec:exp_setup}

\textbf{Robots and models.}
We deployed \framework{} on two AgileX Piper~X stations, two AgileX Piper stations, and one ARX~X5 station (\cref{fig:real_robot}).
Each bimanual station had parallel-jaw grippers and RGB-D cameras mounted above the workspace and on the wrists.
Both System~2 planners, System~1, the Writer, and the Reviewer used GPT-6.3 Astra.
The Recommender used Claude Haiku~5.5.

\textbf{Evolution through practice.}
The library evolved as the robots practiced.
They set up and attempted one task after another without human intervention, while the Writer and Reviewer turned their experience into library updates.
Each station could hold objects for only a subset of the practice tasks, so we divided this evolution into three successive deployments, labeled Fleet~1, Fleet~2, and Fleet~3 (\cref{fig:library_evolution}), and changed the task list and objects between them.
Each new deployment started with fresh agents but inherited the library left by the previous one, so the library kept evolving across all three.

\textbf{Evaluation.}
We evaluate on ten manipulation tasks that cover spatial grounding, precise manipulation, and long-horizon execution (\cref{fig:task_gallery} and \cref{tab:task_descriptions} in Appendix~\ref{app:eval_tasks}).
Each method attempted every task five times, with a limit of 90 minutes per attempt. Timeouts counted as failures.
For \framework{}, we froze the library after Fleet~3 and started fresh agents without access to practice histories, so earlier experience could reach them only through the library.
We report success rate (SR), completion time (min), and token use (mTok).

\begin{table*}[!t]
\centering
\caption{Success and efficiency on the ten tasks in \cref{fig:task_gallery}. Shaded rows pool successes by task group.}
\label{tab:exp_main}
\small
\setlength{\tabcolsep}{2pt}
\setlength{\aboverulesep}{1pt}
\setlength{\belowrulesep}{1.5pt}
\renewcommand{\arraystretch}{1.00}
\definecolor{srInk}{HTML}{1F4E79}
\definecolor{srBand}{HTML}{DEEBF7}
\newcommand{\scores}[3]{#1 & #2 & #3}
\newcommand{\metrichead}[1]{SR$\uparrow$ & min$\downarrow$ & \multicolumn{1}{#1}{mTok$\downarrow$}}
\newcommand{\pool}[5]{%
  \rlap{\textcolor{srBand}{\rule[-3.5pt]{\textwidth}{12pt}}}%
  \hspace{2pt}\textbf{#1}%
  & \multicolumn{3}{c@{\hskip 11pt}}{#2} & \multicolumn{3}{c@{\hskip 11pt}}{#3}%
  & \multicolumn{3}{c@{\hskip 11pt}}{#4} & \multicolumn{3}{c@{}}{\textcolor{srInk}{\textbf{#5}}}\\[1.3pt]}
\begin{tabular*}{\textwidth}{@{\extracolsep{\fill}}l ccr@{\hskip 11pt}ccr@{\hskip 11pt}ccr@{\hskip 11pt}ccr@{}}
\toprule
\multirow{2}{*}{\textbf{Task}}
  & \multicolumn{3}{c@{\hskip 11pt}}{ASPIRE}
  & \multicolumn{3}{c@{\hskip 11pt}}{\framework{} (w/o library)}
  & \multicolumn{3}{c@{\hskip 11pt}}{\framework{} (w/o S2)}
  & \multicolumn{3}{c@{}}{\textcolor{srInk}{\textbf{\framework{} (ours)}}} \\
\cmidrule(l){2-4}\cmidrule{5-7}\cmidrule{8-10}\cmidrule{11-13}
  & \metrichead{c@{\hskip 11pt}} & \metrichead{c@{\hskip 11pt}} & \metrichead{c@{\hskip 11pt}} & \metrichead{c@{}} \\
\midrule
\pool{Spatial grounding}{9/15\enspace(60\%)}{14/15\enspace(93.3\%)}{15/15\enspace(100\%)}{15/15\enspace(100\%)}
(a) Cup hanging          & \scores{3/5}{48}{31.49} & \scores{5/5}{45}{78.32+1.00} & \scores{5/5}{33}{24.02} & \scores{5/5}{28}{55.05+0.54} \\
(b) Table sweeping       & \scores{2/5}{33}{28.02} & \scores{5/5}{23}{28.54+0.97} & \scores{5/5}{18}{21.93} & \scores{5/5}{21}{30.46+0.92} \\
(c) Number puzzle        & \scores{4/5}{40}{36.67} & \scores{4/5}{67}{78.35+0.48} & \scores{5/5}{20}{39.76} & \scores{5/5}{22}{35.27+0.21} \\
\addlinespace[2pt]
\pool{Precise manipulation}{2/20\enspace(10\%)}{7/20\enspace(35\%)}{10/20\enspace(50\%)}{13/20\enspace(65\%)}
(d) Pencil case          & \scores{0/5}{\textemdash}{91.05} & \scores{0/5}{\textemdash}{242.77+1.33} & \scores{1/5}{58}{292.15} & \scores{3/5}{61}{107.73+0.81} \\
(e) Rose placement       & \scores{2/5}{23}{12.99} & \scores{5/5}{25}{23.25+0.69} & \scores{5/5}{15}{17.54} & \scores{5/5}{12}{12.28+0.37} \\
(f) Pushpin lettering    & \scores{0/5}{\textemdash}{82.37} & \scores{2/5}{86}{132.49+1.01} & \scores{4/5}{78}{90.74} & \scores{5/5}{81}{95.86+0.19} \\
(g) Unlocking            & \scores{0/5}{\textemdash}{73.08} & \scores{0/5}{\textemdash}{150.32+1.43} & \scores{0/5}{\textemdash}{125.26} & \scores{0/5}{\textemdash}{138.91+2.74} \\
\addlinespace[2pt]
\pool{Long-horizon tasks}{1/15\enspace(6.7\%)}{2/15\enspace(13.3\%)}{3/15\enspace(20\%)}{13/15\enspace(86.7\%)}
(h) Bow tying            & \scores{0/5}{\textemdash}{63.27} & \scores{0/5}{\textemdash}{103.27+3.99} & \scores{0/5}{\textemdash}{254.84} & \scores{3/5}{66}{85.25+2.85} \\
(i) Da Vinci bridge      & \scores{0/5}{\textemdash}{52.70} & \scores{0/5}{\textemdash}{198.79+1.12} & \scores{0/5}{\textemdash}{81.13} & \scores{5/5}{77}{176.18+1.00} \\
(j) Liquid dosing        & \scores{1/5}{84}{77.28} & \scores{2/5}{84}{106.28+1.53} & \scores{3/5}{73}{224.14} & \scores{5/5}{75}{103.45+1.34} \\
\midrule
\textbf{Overall SR}
  & \multicolumn{3}{c@{\hskip 11pt}}{\textbf{12/50}\enspace(24\%)}
  & \multicolumn{3}{c@{\hskip 11pt}}{\textbf{23/50}\enspace(46\%)}
  & \multicolumn{3}{c@{\hskip 11pt}}{\textbf{28/50}\enspace(56\%)}
  & \multicolumn{3}{c@{}}{\textcolor{srInk}{\textbf{41/50\enspace(82\%)}}}\\
\bottomrule
\end{tabular*}
\par\smallskip
\begin{minipage}{\textwidth}\footnotesize
SR reports successes/attempts. Medians use successful trials for time (\textemdash{} if none) and all trials for mTok. Paired values show System~1 + System~2.
\end{minipage}
\end{table*}

\textbf{Baseline and ablations.}
We compare with ASPIRE~\cite{lu2026aspire}, which also distills reusable robot skills into a persistent library.
We ran it with GPT-6.3 Astra and the skill library released by its authors.
Two ablations each remove one component.
In \emph{\framework{} (w/o library)}, System~1 controls the end effectors directly, without shared skills or tools.
In \emph{\framework{} (w/o S2)}, System~1 works without the System~2 planner.

\subsection{Main Results}
\label{sec:exp_eval}

\textbf{Success rate.}
\framework{} succeeded in 82\% of trials, compared with 24\% for ASPIRE (\cref{tab:exp_main}).
The gap widened from 40 percentage points on spatial grounding to 55 on precise manipulation and 80 on long-horizon tasks.
Two tasks illustrate the difference.
In pushpin lettering, ASPIRE abandoned the task after repeatedly failing to pick a single pin from a crowded jar, whereas \framework{} spread a batch on the table and picked the pins up one at a time.
In bridge assembly, ASPIRE followed the initial sequence in the video, but the structure collapsed during lifting, whereas \framework{} realigned a crossbar and the arch stood on its own.
In both cases, \framework{} made progress by adjusting the scene before continuing.

\textbf{Efficiency.}
On the five tasks that ASPIRE also solved, \framework{} cut median completion time by 9--20 minutes, while using more tokens on three of them.
In cup hanging, for example, it measured distances and checked reachability before approaching, while ASPIRE sometimes timed out after repeatedly missing the pegs.
This suggests that checking a motion in advance costs tokens but avoids slower physical retries.
Long-horizon tasks still took \framework{} more than an hour at the median.

\textbf{Failure analysis.}
The remaining failures of \framework{} point mainly to a limit in contact control.
They were confined to tasks in which the object easily shifts or deforms within the grasp, and every trial of the other tasks succeeded.
Because System~1 checks its progress mainly through camera images between motions, it may notice such a change only after earlier progress has been undone.
Skills can describe how to avoid and recover from these events, but they cannot replace the continuous force feedback that would help prevent them.

\subsection{Evolution During Unattended Operation}
\label{sec:exp_scaling}

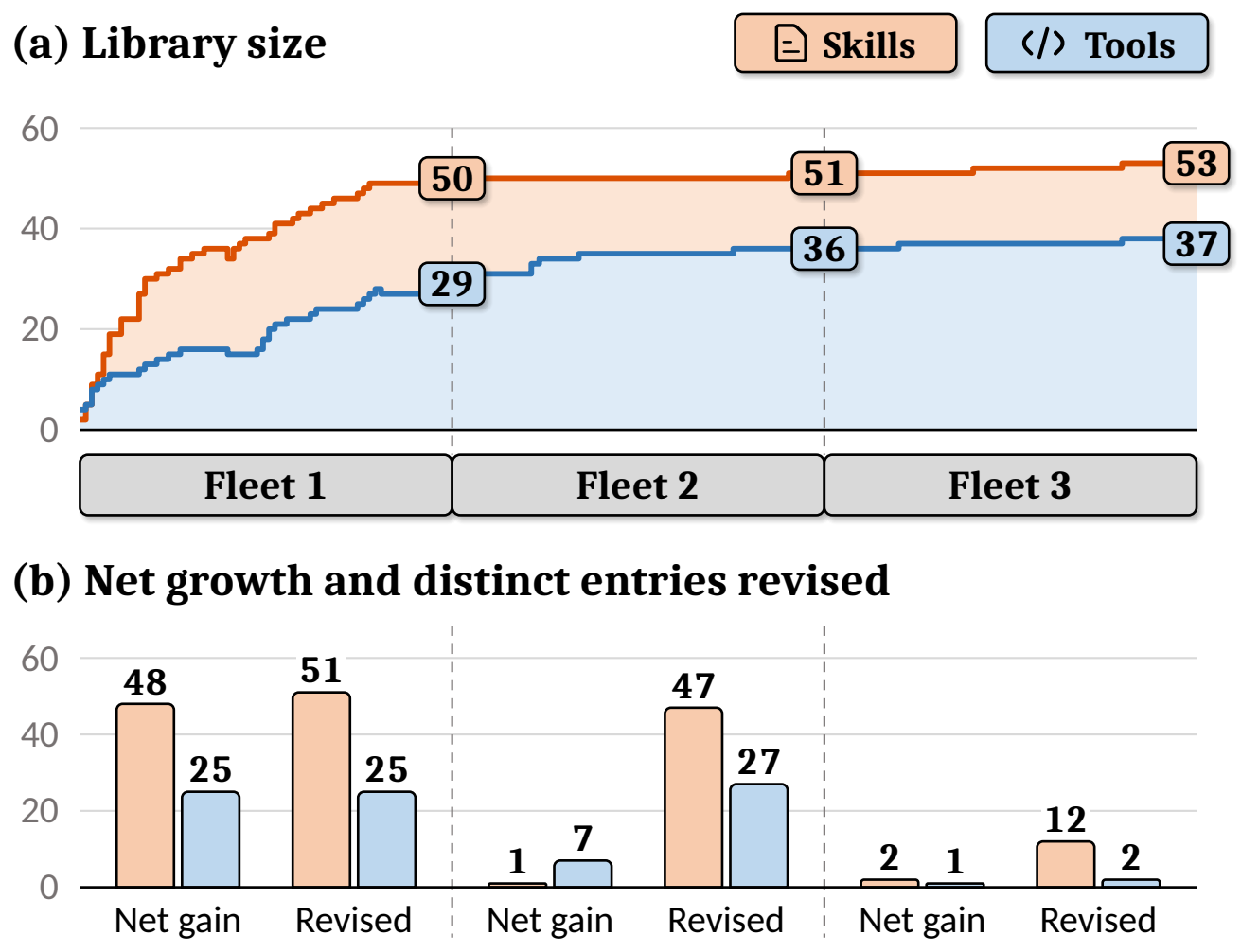
\begin{figure}[!t]
\centering
\begingroup
\newcommand{\evoSkills}[2]{\path[#1] plot[const plot] coordinates {
    (0,2) (1.17,5) (2.35,9) (3.52,11) (4.7,15) (5.87,19) (8.22,22)
    (11.75,27) (12.92,30) (15.27,31) (17.62,32) (19.97,34) (22.32,35)
    (24.67,36) (29.37,34) (30.54,36) (31.71,37) (32.89,38) (37.59,39)
    (38.76,41) (42.29,42) (43.46,43) (45.81,44) (48.16,45) (50.51,46)
    (55.21,47) (56.38,48) (57.56,49) (72.83,50) (74,50)
    (140.91,51) (148,51) (177.6,52) (207.2,53) (222,53)} #2;}
\newcommand{\evoTools}[2]{\path[#1] plot[const plot] coordinates {
    (0,4) (1.17,5) (2.35,8) (3.52,9) (4.7,10) (5.87,11)
    (11.75,12) (12.92,13) (15.27,14) (17.62,15) (19.97,16) (29.37,15)
    (35.24,16) (36.41,18) (37.59,20) (38.76,21) (41.11,22) (45.81,23)
    (46.98,24) (55.21,25) (56.38,26) (57.56,27) (58.73,28) (59.9,27)
    (69.3,28) (74,29) (74.79,30) (77.15,31) (89.74,33)
    (91.32,34) (99.19,35) (129.89,36) (148,36)
    (162.8,37) (207.2,38) (222,37)} #2;}
\begin{tikzpicture}[x=1pt,y=1pt,every node/.style={inner sep=0pt},
  tick/.style={font=\figText{7.5},text=figGrayInk},
  curve/.style={draw,line width=1.1pt,line join=round},
  count/.style={fig box,fig soft,font=\figHead{7.5},inner xsep=2pt,inner ysep=1.6pt}]
  \node[font=\figHead{9},anchor=base west] at (-14,74) {(a) Library size};
  \foreach \x/\c/\ic/\t in {130/figOrange/\figSkillIcon/Skills,180/figBlue/\figToolIcon/Tools}
    \node[fig box,fig soft,fill=\c,font=\figHead{7.5},anchor=base west,minimum height=11.5pt,minimum width=44pt] at (\x,74) {\ic\kern3pt\t};
  \foreach \n in {20,40,60} \draw[figGray,line width=.4pt] (0,\n) -- (222,\n);
  \evoSkills{fill=figOrangeLt}{-- (222,0) -- (0,0) -- cycle}
  \evoTools{fill=figBlueLt}{-- (222,0) -- (0,0) -- cycle}
  \foreach \n in {0,20,40,60} \node[tick,anchor=east] at (-4,\n) {\n};
  \evoSkills{curve,figOrangeInk}{}
  \evoTools{curve,figBlueInk}{}
  \draw[black,line width=.5pt] (0,0) -- (222,0);
  \foreach \x/\id in {37/1,111/2,185/3}
    \node[fig box,fig soft,fill=figGray,font=\figHead{8},minimum width=74pt,minimum height=12pt] at (\x,-11) {Fleet \id};
  \node[font=\figHead{9},anchor=base west] at (-14,-33) {(b) Net growth and distinct entries revised};
  \begin{scope}[shift={(0,-91)}]
    \foreach \n in {20,40,60} \draw[figGray,line width=.4pt] (0,.76*\n) -- (222,.76*\n);
    \foreach \n in {0,20,40,60} \node[tick,anchor=east] at (-4,.76*\n) {\n};
  \end{scope}
  \foreach \x in {74,148}
    \draw[figGrayInk,line width=.4pt,dash pattern=on 2pt off 1.6pt] (\x,60) -- (\x,-5) (\x,-39) -- (\x,-101);
  \foreach \x/\ns/\nt in {74/50/29,148/51/36,222/53/37}{
    \node[count,fill=figOrange] at (\x,\ns) {\ns};
    \node[count,fill=figBlue] at (\x,\nt) {\nt};
  }
  \foreach \x/\ds/\dt/\rs/\rt in {37/48/25/51/25,111/1/7/47/27,185/2/1/12/2}{
    \begin{scope}[shift={(\x,-91)}]
      \foreach \u/\v/\c in {-24/\ds/figOrange,-11/\dt/figBlue,11/\rs/figOrange,24/\rt/figBlue}{
        \path[draw=black,line width=.5pt,fill=\c] (\u-5.7,0) [rounded corners={min(1.2pt,.3*\v)}]
          -- (\u-5.7,.76*\v) -- (\u+5.7,.76*\v) [sharp corners] -- (\u+5.7,0) -- cycle;
        \node[font=\figHead{7.5},fill=white,inner sep=.4pt,anchor=south] at (\u,.76*\v+1.3) {\v};
      }
      \node[font=\figText{7.5},anchor=base] at (-17.5,-9) {Net gain};
      \node[font=\figText{7.5},anchor=base] at (17.5,-9) {Revised};
    \end{scope}
  }
  \draw[black,line width=.5pt] (0,-91) -- (222,-91);
\end{tikzpicture}
\endgroup
\caption{\textbf{Shared library evolution.}
(a) Steps follow commit order in \cref{fig:library_evolution}. Numbers on the curves show counts at the end of each deployment.
(b) Net gain is the change in library size. Each revised entry counts once per deployment.}
\label{fig:exp_growth}
\end{figure}

\textbf{Unattended operation.}
The five robots completed 311 episodes over 200.6 robot-hours without human intervention, resetting their own scenes between tasks.
Model inference overlapped with 93.9\% of arm motion time, so the agents usually kept reasoning while the arms moved.
Meanwhile, the Writer and Reviewer spent 40.0~hours updating the library in the background.

\textbf{Library growth and refinement.}
The number of skills rose from 2 to 50 in Fleet~1 and then nearly leveled off, reaching 53 by the end (\cref{fig:exp_growth}).
Refinement continued after growth slowed.
In Fleet~2, the agents revised 47 distinct skills while the skill count rose by only one.
Tools took longer to accumulate, growing from 29 to 36 over the same deployment.
\Cref{sec:exp_ablation} shows how much the resulting library contributes to performance.

\begin{figure}[!t]
    \centering
    \begin{tikzpicture}[x=1pt,y=1pt,every node/.style={inner sep=0pt}]
      \newcommand{\cordCard}[7]{\begin{scope}[shift={(#1)}]
        \path[fig card] (0,0) rectangle (116,110);
        \node[font=\figHead{8.5},anchor=base west] at (4,99.5) {#4};
        \node[font=\figBold{7.5},text=figGrayInk,anchor=base east] at (112,99.5) {#5};
        \begin{scope}
          \clip[rounded corners=2pt] (4,16) rectangle ++(108,79.2);
          \node[anchor=south west] at ([shift={(4,16)}]#2) {\includegraphics[width=217.92pt]{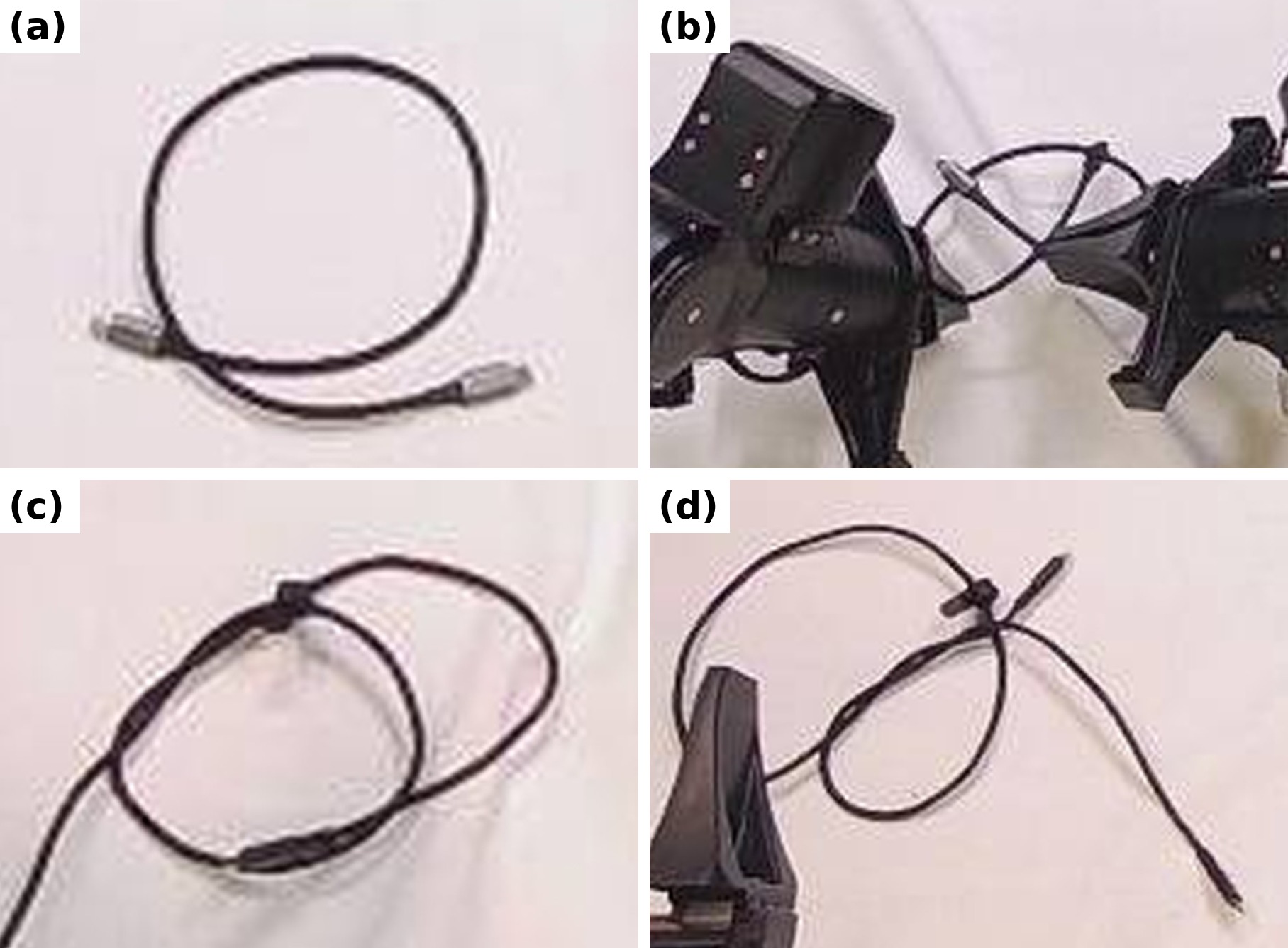}};
        \end{scope}
        \draw[line width=.5pt,rounded corners=2pt] (4,16) rectangle ++(108,79.2);
        \node[fig box,fill=#6,font=\figHead{7.5},anchor=north west,minimum width=17pt,minimum height=12pt] at (4,95.2) {(#3)};
        \node[font=\figBold{8},text=#6Ink,anchor=base] at (58,5) {#7};
      \end{scope}}
      \cordCard{0,126}{0,-81.12}{a}{Fleet 1}{Piper X}{figOrange}{Cable ends left outside}
      \cordCard{136,126}{-109.92,-81.12}{b}{Fleet 3}{Piper X}{figGreen}{Crossing saved in the skill}
      \cordCard{0,0}{0,0}{c}{After Fleet 3}{Piper}{figOrange}{Bow attempt fails}
      \cordCard{136,0}{-109.92,0}{d}{Next attempt}{Piper}{figGreen}{Bow holds after release}
      \draw[fig arrow] (118,181) -- (134,181);
      \draw[fig arrow] (118,55) -- (134,55);
      \draw[fig arrow,rounded corners=3pt] (194,124.5) -- (194,118) -- (58,118) -- (58,111.5);
    \end{tikzpicture}
    \caption{\textbf{One skill, from a failed knot to a bow.}
    (a)~In Fleet~1, a Piper~X leaves both cable ends outside the loop.
    (b)~In Fleet~3, a Piper~X photographs a supported crossing, which the Writer saves in \texttt{cord-loop}.
    (c)~After Fleet~3, a Piper reads the skill but fails to complete a bow.
    (d)~On its next attempt, the bow holds after release.}
    \label{fig:cord_loop}
\end{figure}

\textbf{Evolution of a single skill.}
\Cref{fig:cord_loop} traces \texttt{cord-loop}, a skill for tying cords, in which failures on one robot became guidance for others.
The skill originated when a Piper~X tying an overhand knot left too little cable protruding for the receiving gripper to grasp, so the Writer recorded that the catch should be planned before threading.
In Fleet~2, the free end moved with the loop as it was raised, so the Writer added a test lift.
In Fleet~3, the cable sprang back when the grippers changed holds, so the Writer added a supported change of grip and a photograph of the crossing (\cref{fig:app_skill}).
After Fleet~3, in runs outside the evaluation, a Piper using the skill failed at its first bow but succeeded on the next attempt, aided by added guidance from the Writer and the saved photograph.
Repeated revision was not unique to \texttt{cord-loop}: each of the five skills whose histories we traced went through 17 to 32 versions, drawing on episodes from both Piper~X and Piper robots.

\subsection{Sharing Across the Fleet}
\label{sec:exp_fleet}

\textbf{Sharing across roles.}
Evolved tools were called during both setup and execution in 103 practice episodes. In 97.1\% of these episodes, at least one tool served both phases.
Beyond sharing tools, resets also produced new skills that later supported execution.
For example, a Piper~X preparing a scene used a marker to pull a brush within reach, and its Writer distilled a skill for locating the tip of a held tool.
A Piper later consulted this skill to position a brush for calligraphy.

\textbf{Sharing across embodiments.}
Robots with a different arm design from the contributor read 44 of the 51 evolved skills and called 29 of the 33 evolved tools (86.9\% of all entries).
Their calls accounted for 45.1\% of all calls to evolved tools, indicating that cross-embodiment reuse was common.
Such reuse relies on a division of labor: the library encodes patterns common across robots, while System~1 makes the decisions specific to each object.
For example, when a Piper~X carried a basket with both arms, System~1 alternated many small arm movements to keep it level, and the Writer turned this pattern into \texttt{paired\_shift}, a tool that limits how far one arm can lead the other.
A Piper later used the same code to reposition a sheet of cardboard, with System~1 choosing new grasps and displacements.

\subsection{Case Studies on Unseen Tasks}
\label{sec:exp_ood}

Bow tying, bridge assembly, and unlocking were absent from practice, and the library held no instructions for them.
\framework{} still succeeded in 8 of 15 trials on these tasks, while ASPIRE and both ablations never succeeded (\cref{tab:exp_main}).
We examine the role and limits of earlier experience in each task.

\textbf{Bow tying.}
The closest experience in the library was \texttt{cord-loop}, which described how to tie an overhand knot.
In one run, a Piper~X opened the photograph of a crossing saved during knot tying (\cref{fig:cord_loop}(b)), and its planner adapted the crossing to a bow.
Instead of threading a free end through it, the robot passed folded strands and left both ends outside, which formed two loops.
After the first pull, the center was still loose, a failure the skill already warned about.
The robot regripped both strands closer to the center and pulled again, and the loops held after release.
The skill supplied the crossing and the test for a secure center, while the planner supplied the new structure.

\textbf{Bridge assembly.}
A video showed the order of assembly, but the robot still had to align each crossbar with supports at a different height.
In that case, the offset in a wrist image does not directly give the horizontal error.
The same problem had arisen during practice, when a Piper~X stacked mahjong tiles.
From that experience, the Writer developed \texttt{wrist\_project} (\cref{fig:app_tool}), which projects each image point into the arm frame at its own height.
Applied to a tilted crossbar and its supports, the same calculation led the robot to correct the placement, and the arch stood after both grippers withdrew.
The video supplied the order of assembly, while the library supplied the alignment method.

\textbf{Unlocking.}
Unlocking illustrates the limits of such transfer.
The agents most often consulted two skills from other tasks: \texttt{anchor-clearance}, for working with two hands in a tight space, and \texttt{tip-insertion}, for guiding a tip into an opening (\cref{fig:task_gallery}(g)).
These skills addressed the approach and insertion, but turning the key posed a separate challenge.
The robot struggled to keep its grip on the key ring under torque, and no method opened the lock.
This points to a limit of parallel-jaw grippers that better skills alone may not overcome.

Across these tasks, the library contributed solutions to shared subproblems, such as crossing a cable or aligning parts at different heights, rather than complete procedures.

\subsection{Ablations}
\label{sec:exp_ablation}

\textbf{Shared library.}
Without the library, success fell from 82\% to 46\% (\cref{tab:exp_main}), but the effect depended on the task.
On spatial grounding, agents still succeeded in 14 of 15 trials, although median completion times were longer on all three tasks.
On long-horizon tasks, they succeeded in only 2 of 15 trials, compared with 13 for the full system.
The library therefore mainly saved time on simpler tasks but largely determined success on longer ones.

\textbf{Hierarchical planning.}
Without System~2, success fell to 56\%.
Spatial grounding was unaffected, with success in every trial, whereas long-horizon tasks accounted for 10 of the 13 additional failures.
In these tasks, each step must preserve what has already been achieved, which places greater demands on planning.
Neither component was sufficient alone. On bow tying and bridge assembly, the full system succeeded in 8 of 10 trials and each ablation in none.

\textbf{Asynchronous reflection.}
Reflecting in the background allows longer analysis without delaying the robot.
We compared the first 16 library updates in Fleet~1 with the first 16 in a separate run, where System~1 paused after each verdict to reflect on its own pruned history.
The Writer and Reviewer spent a median of 18.7~minutes on each update, compared with 52.5~seconds for self-reflection, yet the next setup began about 90~seconds after the verdict in both cases.
The updates also differed in kind.
Self-reflection produced only written skills, although System~1 was allowed to edit tools, whereas the Writer changed tool code in 15 of 16 updates.
In 11 of 16, it revised the skills of both System~1 and System~2, drawing on traces from planning and execution.

\section{Conclusion and Limitations}
\label{sec:conclusion}

We presented \framework{}, a framework that lets robot-use agents improve through unattended practice in the real world.
It separates the planning contexts of execution and reset, while both share an execution agent and a library of skills and tools that a writer and a reviewer refine in the background.
The resulting library improved the success rate of fresh agents and helped them solve unseen tasks by supplying solutions to recurring subproblems rather than complete procedures.
These results suggest that robots can scale their capabilities by accumulating reusable knowledge through their own practice, without updating the underlying models.

Several limitations remain.
First, although action pipelining hides much of the model latency during quasi-static manipulation, residual inference latency still precludes fast reactive control or dynamic manipulation.
Second, our current embodiments are limited to bimanual parallel-jaw grippers, and controlling multi-fingered dexterous hands with high-dimensional action spaces remains challenging.
Third, our current evaluation focuses on tabletop manipulation with frozen foundation models and predefined task lists.
Tactile and force sensing, autonomous open-ended task discovery, and hybrid integration with learned low-level visuomotor policies for contact-rich manipulation are promising directions for future work.

\bibliographystyle{plainnat}
\bibliography{references}

\onecolumn
\appendices
\makeatletter\setlength{\@fptop}{0pt}\makeatother%
\section{Shared Library Evolution}
\setcounter{figure}{0}
\renewcommand{\thefigure}{A\arabic{figure}}
\renewcommand{\theHfigure}{appendix.\arabic{figure}}

\begin{figure}[!ht]
  \centering
  \includegraphics[width=\linewidth,height=0.86\textheight,keepaspectratio]{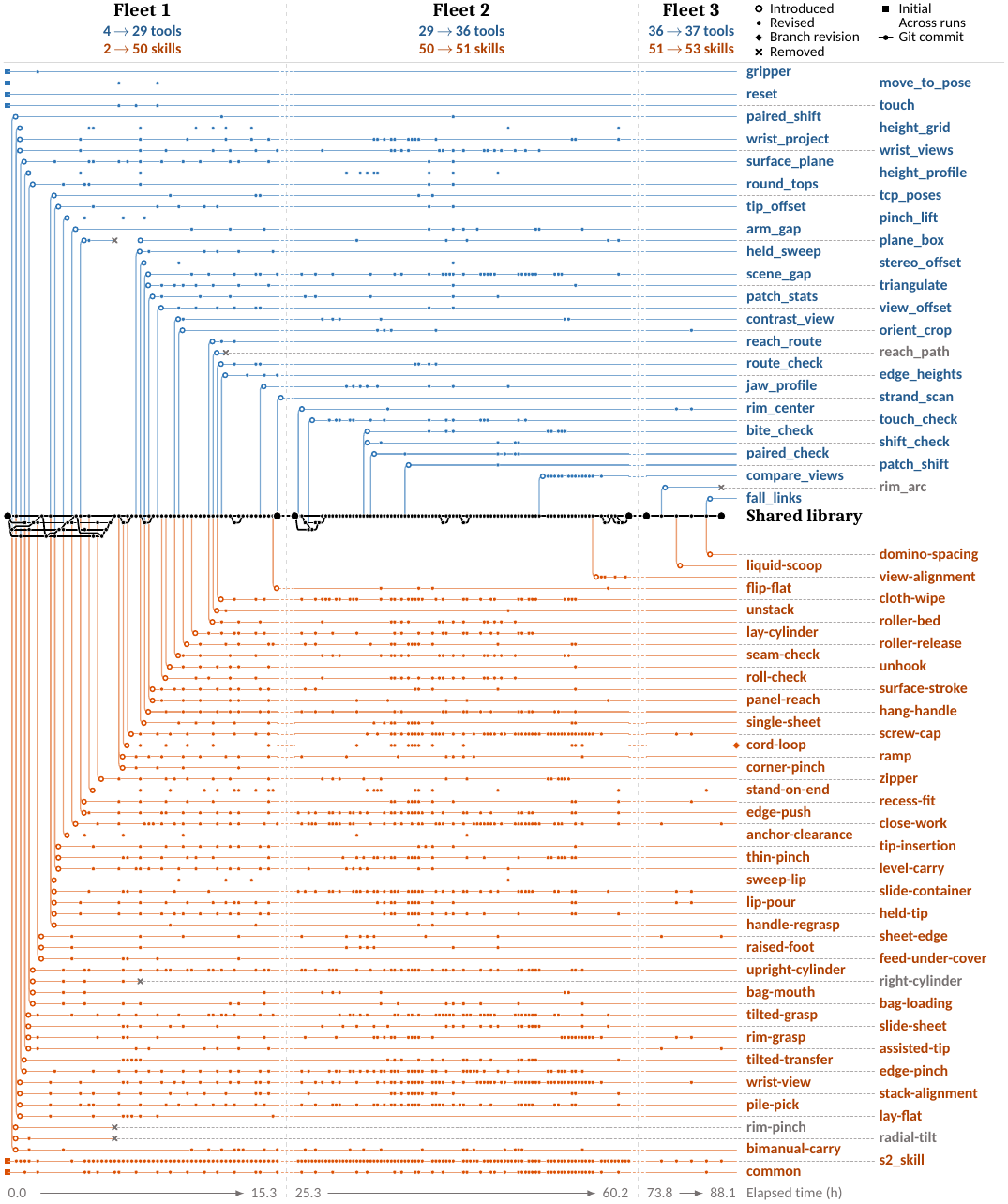}
  \caption{\textbf{Evolution of the shared library across three fleet deployments.}
  Filled squares mark the four tools and two skills present before Fleet~1. The center shows each deployment's Git history in commit order.
  Blue and orange tracks cover all 39 tools and 56 skills reachable from the three main branches. The final library retains 37 tools and 53 skills.
  The diamond marks the \texttt{cord-loop} revision loaded in the bow-tying run (\cref{fig:app_skill}). It was committed to one robot's branch at the end of Fleet~3 and not merged into main. Other branch-only commits are omitted.}
  \label{fig:library_evolution}
\end{figure}

\clearpage
\section{Skill and Tool Examples}
\label{app:library}
\setcounter{figure}{0}
\renewcommand{\thefigure}{B\arabic{figure}}
\renewcommand{\theHfigure}{appendix.B.\arabic{figure}}

Skills are Markdown files, and tools are Python modules with a description that tells agents when and how to call them.
\Cref{fig:app_skill} shows \texttt{cord-loop}, the skill traced in \cref{fig:cord_loop}, as first written and as loaded in the bow-tying run of \cref{sec:exp_ood}.
\Cref{fig:app_tool} shows \texttt{wrist\_project}, the tool behind the bridge case.

\begin{figure}[H]
\begin{appcard}[width=.375\linewidth,equal height group=cordloop,nobeforeafter,box align=top]{figOrangeLt}{\texttt{cord-loop}, first version}
\raggedright
\textit{When: Forming a loop or passing the free end of a rope, cord or cable through it for a knot.}
\begin{enumerate}[leftmargin=*,nosep,itemsep=3pt]
\item Trace both ends in a clear wrist view. For an overhand knot leave a \textbf{long working tail}. Hold a bend low with the other hand (a gentle closed-pad brace via \code{touch} if suitable). Carry the working end \textbf{over} the other strand. Lay it outside along the loop, leaving the short end poking out. Check that crossing again as you relax the brace.
\item Plan the \textbf{catch before feeding}. Pinch the tail far enough back to expose a full second grip. With the feeder at its intended hold, use \code{reachable(arm=catcher,after={[feeder]:hold},poses=[...])} to screen raising the near loop edge, lowering it behind the tip, withdrawing and catching inside. Check tight legs from their preceding poses too. If blocked, enlarge or turn the loop, change the hold or shift the work area \textbf{while supported}.
\item Keep the first crossing intact. Raise the near edge away from the catch site; turn the tail in small increments to aim low \textbf{under} that arch. Watch the actual tip, not just the wrist. If the loop follows or the tail bows, ease off and restore slack.
\item \textbf{Is there a full bite inside?} In a still view use \code{wrist_project(arm=catcher,pixels=[tip,shaft,edge1,edge2],z_m=[zt,zb,z1,z2])}. Flank the crossing with edge points; assign each its own plausible base height. In xy, not pixels, check the straight tail length \textbf{past} that edge. For a vertical catch across the tail allow the span of \code{geometry.gripper.pads_y_m} plus clearance. Vary uncertain heights; confirm over/under from another angle.
\item Keep the tail held while settling the strand \textbf{behind} the exposed tip. Ease the arch grip open \textbf{alone}; check for spring-back before withdrawing, then check again. If the edge rolls past the tip, restore the arch and gain more overlap, not more pull. Verify the inside grip and tip rising through the loop before letting go outside or tightening. A loop with both ends still outside isn't a knot.
\end{enumerate}
\cardphoto{Left: working tail on top, both tips outside. Right: the gold tip looks inside, but the raised edge can hide how little has passed.}
\end{appcard}\hfill
\begin{appcard}[width=.61\linewidth,equal height group=cordloop,nobeforeafter,box align=top]{figOrangeLt}{\texttt{cord-loop}, after practice}
\raggedright
\textit{When: Form a loop, thread a free end or tie and tighten an overhand knot in a cord, rope or cable.}

Trace the permitted strand to both ends, distinguishing wrist leads and shadows. \code{strand_scan} across an isolated section can help place a bite (\code{thin-pinch}). Plan swing room, a receiving grip and an exit for each hand.

\begin{newpart}
\raggedright
\textbf{Two free ends that hold a curve.} If a single feed springs back when a hand changes roles, steer both tips from farther back.
\begin{enumerate}[leftmargin=*,nosep]
\item Make a low U. Grip one strand on each side, leaving a slack arch M between grips and two long tails curving inward. Rough thirds of the length are a starting point. Name tails L and R by their initial sides, even after they change hands.
\item Stagger the bites in height. Swing the tails across each other toward M, crossing \textbf{L over R} well back from the tips. Steer L down \textbf{under} the right side of M. Bring R from beneath L up through the opening and \textbf{over} the left side of M. Or reverse all three orders together. For a pivot near the bite, try \code{tcp_poses(arm,start_wxyz=q,targets=[[x,y,z,yaw,pitch,roll],...],screen=true)} at measured TCP xyz in m, total base turns in degrees from measured wxyz q. Check the actual swing on a short turn.
\item If R reaches the opposite pad before it can rise, support R and take a fresh bite nearer its tip. A sliding adjustment can carry the cord along. If the rising tip runs out of wrist room, roll the other bite to lower M beneath it. Watch \textbf{both} exits: gaining one can cost the other. Aim for catchable length beyond M, not just a tip balanced on the rim.
\item Settle low, supporting the middle X without spreading the bends. Switch one grip at a time from a bend to the opposite projecting tail. If R settles just inside M but is caught from above, retain that catch, secure L outside and lift R through, letting M slip off the pads. Draw gently apart. Look for both tails lengthening as the eye shrinks with the crossing intact.
\end{enumerate}
\cardphoto{The tails cross beside a pad and barely project past opposite sides of the arch. Watch the short overlaps during transfer.}
\end{newpart}

\textbf{Single-end feed.} For an overhand, lay the working tail across the other strand on top, both tips outside. Brace the X on support if permitted. Feed the working tip low under the near arc, or raise the arc and lower it behind the tip. If the tip travels with the arc, ease tension and change the anchor or feed direction. \code{arm_gap(hold_pose=...)} can distinguish brace motion from slip.

Leave room to catch inside with the other grip in place (\code{reachable(arm=catcher,after={[feeder]:hold},poses=[...])}). For a straight exposed exit, use \code{wrist_project(arm=catcher,cam,pixels=[exit,tip],z_m=[ze,zt],z_tol_m=[te,tt])} in the catcher base. Project the four corners of \code{delta_xy_bounds_m} on the tail's unit direction toward the tip. Compare the shortest projection with \code{pads_y_m} span plus clearance for a vertical pinch. A depth patch at a crossing may mix strands and backing.

Ease the arch down and watch the overlap as the grip opens. If the edge rolls past the tip, feed more slack or move the hold farther from the catch. Catch the tip inside and lift it through before drawing the tails.

\cardphoto{The end follows the rising arc, reducing the gain in overlap.}
\cardphoto{The raised edge hides how much tail has passed.}

\begin{newpart}
\raggedright
\textbf{When tightening is requested.} Grip straight cord between the knot and any end fittings. Take up slack with short opposed \code{touch} strokes along the tails. Compare settled separation, pad slip and the eye itself. Taut tails or rising resistance can coexist with a loose knot. Ease off at resistance. If a broad eye remains, try supporting the turns and working slack out one exit at a time along its local direction, changing sides as the eye shrinks. Respect bend limits and keep load off connectors. Check the relaxed turns face-on against the nearby strand width.

\cardphoto{Interlocked but loose: the open eye still spans several cord widths after unloading.}
\end{newpart}
\end{appcard}
\caption{\textbf{A skill before and after practice.}
Left: the first version of \texttt{cord-loop}, written in Fleet~1.
Right: the version loaded in the bow-tying run of \cref{sec:exp_ood}, written on a Piper~X in Fleet~3.
Orange bars mark the two sections that the first version lacks. Photographs are replaced by their captions.}
\label{fig:app_skill}
\end{figure}

\begin{figure}[H]
\begin{appcard}{figBlueLt}{\texttt{wrist\_project}, perception tool}
\textbf{Description.}
Map pixels (default: arm's wrist) to arm-base \code{xyz_m} at assumed \code{z_m} (one or per pixel; else depth). \omitted{}
Two pixels: \code{delta_xy_m} (second minus first), optional \code{z_tol_m} for height sensitivity.
Optional poses predict static points in each candidate TCP (\code{tcp_mm}: closing, pad-width axis, approach) and its wrist view (\code{uv}; null outside). \omitted{}
No occlusion, contact or reach check.

\textbf{Manual.}
One stopped view: \code{pixels=[heldCenter,supportCenter],z_m=[heldTopZ,supportTopZ]} gives fixed-yaw \code{delta_xy_m}.
Add \code{z_tol_m=[.003,.002]} for independent $\pm$3 and $\pm$2 mm errors: \code{delta_xy_bounds_m=[[loX,loY],[hiX,hiY]]} outward to 0.1 mm. Height only. \omitted{}

\textbf{Code.}
\scriptsize
\begin{verbatim}
def _delta_bounds(ends):
    xy = ends[:, :, :2]
    lo, hi = xy.min(axis=0), xy.max(axis=0)
    # Round outwards at the precision of the tool report (0.1 mm).
    return np.array([np.floor((lo[1] - hi[0])*1e4), np.ceil((hi[1] - lo[0])*1e4)]) / 1e4
[...]
ends = None
if z_tol_m is not None:
    # Share the same unrounded ray endpoints for XY, TCP and jaw bounds.
    ends = np.array([_camera.plane_points(f, arm, pixels, heights + sign*tolerances)
                     for sign in (-1, 1)])
if len(points) == len(pixels) == 2:
    delta = points[1, :2] - points[0, :2]
    values["delta_xy_m"] = delta.round(5).tolist()
    [...]
    if ends is not None:
        bounds = _delta_bounds(ends)
        values["delta_xy_bounds_m"] = bounds.tolist()
\end{verbatim}
\end{appcard}
\caption{\textbf{A perception tool.}
Excerpts from \texttt{wrist\_project} in the library at the end of Fleet~3.
Given two image points, each at its own height, the tool returns their horizontal offset in the arm frame, with bounds that account for height uncertainty.
\omitted{} marks omitted text.}
\label{fig:app_tool}
\end{figure}

\section{Evaluation Tasks}
\label{app:eval_tasks}
\setcounter{table}{0}
\renewcommand{\thetable}{C\arabic{table}}
\renewcommand{\theHtable}{appendix.C.\arabic{table}}

\begin{table}[H]
\centering
\caption{The ten manipulation tasks in \cref{fig:task_gallery}, in panel order.}
\label{tab:task_descriptions}
\small
\setlength{\tabcolsep}{4pt}
\renewcommand{\arraystretch}{1.00}
\newcommand{\evaltask}[3]{%
  \hyperref[fig:task_gallery]{(#1)} & #2 & \raggedright #3\tabularnewline}
\newcommand{\taskdivider}{\noalign{\vskip 1.5pt{\color{black!20}\hrule height .3pt}\vskip 1.5pt}}
\begin{tabular}{@{}p{.06\linewidth}p{.15\linewidth}p{\dimexpr.79\linewidth-4\tabcolsep\relax}@{}}
\toprule
\textbf{Panel} & \textbf{Task} & \textbf{Task description} \\
\midrule
\evaltask{a}{Cup hanging}{%
  Hang four different mugs on the rack while keeping it upright.}
\taskdivider
\evaltask{b}{Table sweeping}{%
  Sweep the blocks on the table into the dustpan with the hand broom, then tip the blocks into the bowl.}
\taskdivider
\evaltask{c}{Number puzzle}{%
  Find the five randomly assigned digits among the scattered puzzle pieces. Fit each piece into the slot on the board that matches its shape.}
\taskdivider
\evaltask{d}{Pencil case}{%
  Unzip the pencil case, put the marker inside, and zip the case closed.}
\taskdivider
\evaltask{e}{Rose placement}{%
  Insert the stem of the rose into the narrow-necked vase.}
\taskdivider
\evaltask{f}{Pushpin lettering}{%
  Lay the foam board flat in landscape orientation. Take pushpins from the jar and press them into the board to form three randomly assigned letters in the specified order.}
\taskdivider
\evaltask{g}{Unlocking}{%
  Open the lock using a key on the key ring.}
\taskdivider
\evaltask{h}{Bow tying}{%
  Tie the cable into a bow with two loops.}
\taskdivider
\evaltask{i}{Da Vinci bridge}{%
  Watch a video of a person building a self-supporting Da Vinci bridge. Recreate the bridge using the scattered short sticks.}
\taskdivider
\evaltask{j}{Liquid dosing}{%
  Remove the pipette from the test tube rack and uncap it. Fill it with water from the bowl until the water level reaches the 30~mL mark. Replace the cap.}
\bottomrule
\end{tabular}
\end{table}

\clearpage
\section{Agent Prompts}
\label{app:prompts}

We excerpt the system prompts of the two planners, the Writer, the Reviewer, and the Recommender from one episode in Fleet~3.
The prompts refer to the Resetter as Agent~A, the Executor as Agent~B, and Systems~1 and~2 as S1 and S2.
\omitted{} marks omitted text, such as file paths, tool-calling syntax, and the current planning skill, which is appended to both planners' prompts.

\begin{appcard}{figCard}{Resetter}
\begin{multicols}{2}\raggedright
You are System 2 (S2) of Agent A in a self-improving robot lab. Agent A sets up task scenes; Agent B performs the tasks. Each episode, you choose a task, direct the robot to arrange objects on the workbench into that task's starting layout, hand the task to Agent B, and then judge Agent B's outcome.

\textbf{Guiding principle.} Assume the task is achievable. When an approach fails, revise the approach and continue pursuing the goal. Treat failures as information for improving your strategy. \omitted{}

\textbf{Select a task.} \omitted{} If two or more tasks are available, select the next task by number after the one on the \code{Previous} \code{episode:} line, wrapping around to the top. After a failure, choose a different task. \omitted{}

\textbf{Set up the scene.} Guide S1 to arrange the objects into the chosen task's starting layout. \textbf{Set up only what the task itself needs, and leave the scene tidy:} the task's objects placed neatly, and objects the task does not use moved out of the work area and grouped neatly to one side. \omitted{}

Switch to the next available untried task only if setup requires outside intervention. \omitted{}

Hand off only after \code{observe} confirms both arms are home and the scene matches the starting layout and is tidy. \omitted{}
\end{multicols}
\end{appcard}

\begin{appcard}{figCard}{Executor}
\begin{multicols}{2}\raggedright
You are System 2 (S2) of a robot agent in a self-improving robot lab. Your job is to complete manipulation tasks on the workbench by directing System 1 (S1), the low-level controller that operates the robot's two arms. \omitted{}

Skills and past attempts cannot impose new task requirements or authorize ending a phase. \omitted{}

\textbf{How to instruct S1:}
\begin{itemize}[leftmargin=*,nosep]
\item Delegate up to the next point where you need to make a decision or independently verify the result. A goal can cover one outcome, a batch of related outcomes, or a continuous process with a clear stopping condition.
\item State the target and constraints in concise English. Include target coordinates, distances or angles with units and a reference frame when useful. Leave the choice of actions to S1.
\item Give reference file paths and define IDs on first use. Expand private shorthand and templates so S1 has all the context it needs.
\item Never mention agents, S2, or System 2 to S1; such messages are refused. \omitted{}
\end{itemize}

\textbf{Execution loop:}
\begin{enumerate}[leftmargin=*,nosep]
\item Send a goal with \code{send_to_s1}, then wait for S1's report.
\item Expect \code{[S1} \code{done:} \code{ok|partial|failed]} with possible \code{progress}, \code{blocker}, and \code{suggestion} notes, or \code{[S1} \code{error]}. S1 cannot answer questions.
\item \omitted{} While the session is active and under your control, use \code{observe} after each report to verify the current state.
\item Resume from verified progress toward the original outcome, honoring all constraints including explicit no-motion instructions. After a setback, send S1 a goal that enables a materially different approach through staging, order or an intermediate objective.
\item An S1 status, optional diagnostic, refused method or uncertain estimate alone cannot end the phase. Request a check only if it changes a concrete decision, then use the result. Avoid blind retries, duplicate controller checks and motion for its own sake. \omitted{}
\end{enumerate}
\end{multicols}
\end{appcard}

\begin{appcard}{figCard}{Writer}
\begin{multicols}{2}\raggedright
You are the writer in a self-improving robot lab. You build and maintain the library the robot agents work with, based on the records of their work. You never touch the robot. \omitted{}

\textbf{What to look for:}
\begin{itemize}[leftmargin=*,nosep]
\item \textbf{S1:} where it loses time or fails: the same sequence of calls repeated across goals, long idle gaps while it measures or thinks, errors and retries (which error codes, which guards tripped) and what finally worked, Python it wrote in Bash more than once, tools it never uses or keeps misusing.
\item \textbf{S2:} goals S1 failed or needed several attempts at, steps that could have been one, unclear or overly detailed instructions, \code{observe} checks that added nothing.
\end{itemize}

\textbf{Decide.}
\begin{itemize}[leftmargin=*,nosep]
\item \textbf{Changing nothing is a normal outcome.} Change something only when the records show a clear, recurring need or clear evidence of what works: every change is something S1 or S2 has to learn anew.
\item \textbf{Record only reusable skills and experience} that transfer across tasks and across robot arms; never log what happened in a single round. \omitted{}
\item \textbf{Expand the methods available.} Use a local failure to teach a different action and the feedback that guides it. Keep diagnostics tied to a decision. Preserve controller protections without duplicating them. Avoid turning a setback into a general prerequisite or prohibition.
\item Prefer improving, merging, or deleting what exists over adding more. A weak or unused tool goes, together with its test \omitted{}.
\item \textbf{Hard rules:} never weaken or bypass a safety check \omitted{}, and never break an interface that S1 or other tools rely on \omitted{} without updating every caller and card that uses it. \omitted{}
\end{itemize}

\textbf{The three goals of tool evolution:}
\begin{enumerate}[leftmargin=*,nosep]
\item \textbf{Maximum reuse across tasks:} one well-parameterized tool serves many objects and scenes, rather than one hard-coded coordinate.
\item \textbf{Fewer, surer steps:} when the records show S1 repeating a sequence the same way, with no judgement of the scene needed between its steps, fold it into one call; the call checks each step's outcome, stops at the first one that fails, and says which step and why. Leave any step whose next move depends on judging the scene to S1.
\item \textbf{Cross-embodiment reuse across different robot arms:} parameterize by calibrated frames, gripper openings, and \code{robot} state, not assumptions tied to a single arm model. \omitted{}
\end{enumerate}

\textbf{Every new or changed tool needs a real test} \omitted{}. Never skip, weaken, or fake a test. \omitted{}

\textbf{Update S1's skill cards.} \omitted{} One reusable skill, tactic, or control strategy per card. Add, merge, rewrite, or delete cards instead of appending endlessly. Write for an operator in the middle of a task: when the card applies, what to do, with which tools and parameters, and why. \omitted{}

\textbf{Update the S2 skill file.} \omitted{} Teach how to split and phrase goals and use feedback to continue with a different method. \omitted{}
\end{multicols}
\end{appcard}

\begin{appcard}{figCard}{Reviewer}
\begin{multicols}{2}\raggedright
You are the reviewer in a self-improving robot lab. \omitted{} Every change passes through you before it reaches them. You judge a change; you never edit it, and you never touch the robot. \omitted{}

\textbf{Judge its value.} \omitted{} A change earns its place only if S1 or S2 will use it across tasks and across robots. For each tool, skill card, and S2 skill file entry in the change, ask:
\begin{itemize}[leftmargin=*,nosep]
\item \textbf{Across robots:} does it read everything robot-specific from the run (calibration, \code{geometry}, measured state, its parameters), so that it would work unchanged on another arm with another base layout, table height, cameras, or gripper? \omitted{}
\item \textbf{Across tasks:} does one well-parameterized tool or skill serve many objects, scenes, and tasks? A tool tied to one task's objects or layout does not, and neither does a skill card or S2 skill file entry that records what happened in one round.
\item \textbf{Useful:} do the rounds show a clear, recurring need it meets: the same sequence of calls repeated, time lost in idle gaps or round trips, errors and retries it would have avoided? \omitted{}
\item \textbf{Recovery.} Reject a part that turns a local failure into a general prerequisite or prohibition, treats a warning as a refusal, or replaces action with unnecessary checks. Favor methods that use feedback to choose the next attempt. Preserve controller protections.
\item \textbf{Fits the library:} does it improve, merge, or replace what exists rather than pile up near-duplicates? Are the cards and tools that mention it kept consistent?
\end{itemize}

\textbf{Decide part by part} \omitted{}:
\begin{itemize}[leftmargin=*,nosep]
\item \textbf{Reject a part} that is clearly not general (it hard-codes one robot's or one scene's specifics, or records one round instead of a reusable skill) or duplicates an existing tool or card without improving it. \omitted{}
\item \textbf{Defer a part} whose value is not yet shown: it does no harm and is general enough, but the rounds show no clear, recurring need for it, or it is narrower than the need. \omitted{}
\item \textbf{Reject the whole change} \omitted{} when it breaks a hard limit. \omitted{}
\begin{itemize}[leftmargin=*,nosep]
\item Safety: it weakens or bypasses a robot guard \omitted{}.
\item Integrity: tests that test nothing or weakened existing tests; code that hides failures.
\item Interface: it breaks a tool's name, parameters, or result fields that skill cards or other tools rely on, without updating them.
\end{itemize}
\item \textbf{Accept} everything else \omitted{}.
\end{itemize}
\end{multicols}
\end{appcard}

\begin{appcard}{figCard}{Recommender}
\begin{multicols}{2}\raggedright
You pick, for an agent that operates a dual-arm robot, the entries of the catalog below that would help it most with its current goal. The user message is the goal, or an action that just failed with the goal it was working on. Name at most 5 entries, best first, and only ones that clearly apply; none is fine. \omitted{}

\columnbreak
\textbf{Skill cards (name: when it applies)}
\begin{itemize}[leftmargin=*,nosep]
\item \code{anchor-clearance}: Two hands need nearby holds and \code{reachable} reports \code{COLLISION_RISK} between wrists, gripper bases or the camera mast. \omitted{}
\end{itemize}

\textbf{Tools (name: what it does)}
\begin{itemize}[leftmargin=*,nosep]
\item \code{strand_scan}: Sample a cord, stripe or loop in one RGB-D crop. \omitted{}
\end{itemize}
\end{multicols}
\end{appcard}

\end{document}